\documentclass[11pt,a4paper]{article}

\usepackage[left=25mm,right=25mm,top=29.25mm,bottom=20mm,headheight=15pt,headsep=25.1pt,footskip=29.6pt]{geometry}
\usepackage[T1]{fontenc}
\usepackage{amsmath,amssymb}
\usepackage{times}
\usepackage{microtype}
\usepackage{graphicx}
\usepackage[table]{xcolor}
\usepackage{tcolorbox}
\usepackage{booktabs,array,multirow}
\usepackage{algorithm,algpseudocode}
\usepackage{placeins}
\usepackage[font=small,labelfont=normalfont,justification=justified,singlelinecheck=false]{caption}
\usepackage[numbers,sort&compress]{natbib}
\usepackage{fancyhdr}
\usepackage{titlesec}
\usepackage[hypertexnames=false]{hyperref}

\definecolor{resultblue}{RGB}{220,235,247}
\definecolor{preprintblue}{RGB}{56,74,126}
\definecolor{linkblue}{RGB}{0,0,128}
\hypersetup{colorlinks=true,allcolors=linkblue,
  pdftitle={QIRTrack: Quality--Identity Routing for Single Object Tracking}}

\fancypagestyle{preprintfirst}{%
  \fancyhead[R]{\footnotesize\color{black!70}\PreprintDate\quad Preprint}}
\titleformat*{\section}{\large\bfseries}
\titleformat*{\subsection}{\normalsize\bfseries}
\titlespacing*{\section}{0pt}{3.3ex plus .8ex minus .2ex}{1.4ex plus .2ex}
\titlespacing*{\subsection}{0pt}{3ex plus .7ex minus .2ex}{1.3ex plus .2ex}
\newcommand{\PreprintAuthors}{Yuanxi Dong, Chujie Wang, Shenghua Fan, Xi Chen, Chu He}
\newcommand{\PreprintDisplayAuthors}{Yuanxi Dong\textsuperscript{*}\quad Chujie Wang\textsuperscript{*,\textdagger}\quad
  Shenghua Fan\quad Xi Chen\quad Chu He\textsuperscript{\textdagger}}
\newcommand*{\PreprintAffiliations}{Wuhan University}
\newcommand*{\PreprintContact}{yuanxidong@whu.edu.cn}
\newcommand*{\PreprintDate}{2026-12-22}
\newcommand*{\ProjectPageURL}{https://freeneydong.github.io/QIRTrack/}
\newcommand*{\ProjectRepositoryURL}{https://github.com/FreeneyDong/QIRTrack}

\hypersetup{pdfauthor={\PreprintAuthors}}

\begin{document}
\thispagestyle{preprintfirst}
\suppressfloats[t]
\begingroup
  \centering
  {\Large\bfseries QIRTrack: Quality--Identity Routing for Single Object Tracking\par}
  \vspace{0.6em}
  {\large \PreprintDisplayAuthors\par}
  \vspace{0.4em}
  {\footnotesize \PreprintAffiliations\par}
  \vspace{2pt}
  {\footnotesize \textsuperscript{*}\,Equal contribution.\quad \textsuperscript{\textdagger}\,Corresponding authors.\par}
\endgroup
\vspace{15pt}

\begin{tcolorbox}[colback=white,colframe=preprintblue,boxrule=0.9pt,arc=2mm,
  left=8.7mm,right=8.7mm,top=3mm,bottom=2.6mm,boxsep=0.5mm,after skip=0.7em]
  {\centering\large\bfseries\color{preprintblue}Abstract\par}
  \vspace{5pt}
  {\renewenvironment{abstract}{\noindent\ignorespaces}{\par}%
    \begin{abstract}
Single object tracking localises a specified target throughout a video. Yet trackers can remain confident during persistent localisation errors, termed \textbf{confident drift}. Existing vision language trackers may trigger semantic intervention too late. Moreover, combining localisation quality and identity evidence into a single confidence score can conceal their informative agreement and conflict. To address these issues, we propose \textbf{QIRTrack}, a selective external verification and recovery framework for mitigating confident drift. It comprises two complementary components: a \textbf{Bounding Box Quality Predictor (BQP)}, which estimates localisation quality from visual features, causal trajectories and box geometry to determine when semantic verification is needed; and a \textbf{Quadrant-based Intervention Controller (QIC)}, which organises quality estimates and multimodal large language model identity judgements into four quadrants, exploiting their agreement and conflict to guide recovery. Candidate verification guards state updates, while a protected identity codebook maintains reliable historical references for future checks. Experiments across three benchmarks and three trackers show improved tracking accuracy and reduced confident drift, with 18.22\% fewer error frames within fixed confident drift events on LaSOT with ARTrackV2-B256.
\end{abstract}
}
  \vspace{0.75em}
  {\footnotesize\renewcommand{\arraystretch}{0.91}%
  \noindent\begin{tabular}{@{}p{69.5pt}@{}l@{}}
    \textbf{Contact:} & \href{mailto:\PreprintContact}{\texttt{\PreprintContact}}\\
    \textbf{Project Page:} & \expandafter\url\expandafter{\ProjectPageURL}\\
    \textbf{Code:} & \expandafter\url\expandafter{\ProjectRepositoryURL}
  \end{tabular}\par}
\end{tcolorbox}

\section{Introduction}
\label{sec:intro}

\begin{figure}[!t]
  \centering
  \includegraphics[width=.56\linewidth,height=.69\textheight,keepaspectratio]{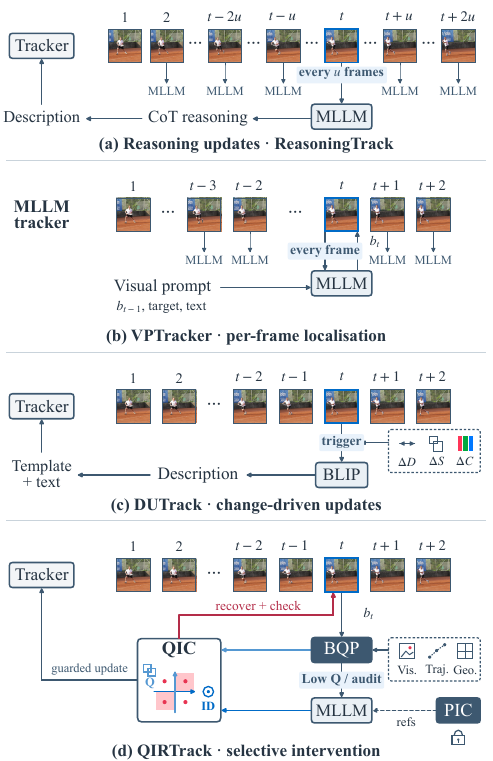}
  \caption{Comparison of semantic intervention strategies in visual tracking. (a) ReasoningTrack~\cite{Wang2025ReasoningTrack}: periodic description updates. (b) VPTracker~\cite{Wang2025VPTracker}: localisation every frame. (c) DUTrack~\cite{Li2025DUTrack}: change-triggered language updates. (d) QIRTrack: selective verification and separate quality/identity evidence for guarded recovery and feedback.}
  \label{fig:evidence_comparison}
\end{figure}

Single object tracking localises a target specified in the first frame through appearance correspondence and temporal consistency. Representative approaches learn target--search interactions, as in OSTrack~\cite{Ye2022OSTrack}, or autoregressive prediction, as in ARTrackV2~\cite{Bai2024ARTrackV2}. Nevertheless, occlusion, appearance changes and distractors can disrupt localisation and identity preservation.

External quality estimation assesses box accuracy, while semantic verification checks identity. Multimodal large language model (MLLM) assisted trackers use semantics for proposals, reasoning and reference updates, including ChatTracker~\cite{Sun2024ChatTracker}, MSRTrack~\cite{Shen2026MSRTrack} and ReasoningTrack~\cite{Wang2025ReasoningTrack}. Yet confident mistakes can evade correction~\cite{Wang2025SOIBench}: semantic access determines neither when to intervene nor whether to trust a correction.

We term persistent localisation errors with high native certainty \textbf{confident drift}; distractor locks form an important identity-error subtype. Across three architectures, errors often start within local search. Controlled cases further reveal boundary readout failures despite retained target evidence and persistent errors sustained by box feedback (Sec.~\ref{sec:exp_error_process}). Thus error initiation and propagation can escape native error awareness, raising three questions: \emph{When to intervene? How to intervene? When to write back?}

Late queries allow errors to propagate and contaminate MLLM references. Even timely queries can misjudge identity or boundaries, while averaging quality and identity can conceal their agreement, conflict or estimation failures. We therefore need timely evidence to restore awareness, verified corrections to interrupt propagation, and protected references to reduce future errors without indiscriminately resetting useful history.

To meet these needs, \textbf{QIRTrack} preserves quality and identity as distinct evidence for selective verification, recovery and feedback (Fig.~\ref{fig:evidence_comparison}).

The \textbf{Bounding Box Quality Predictor (BQP)} attends to target references, current regions and causal history, then incorporates geometry to predict an intersection over union (IoU) distribution. Low quality triggers verification; semantic checks and audits can expose overestimation or underestimation. The \textbf{Quadrant-based Intervention Controller (QIC)} routes rejected identity to recovery and low quality with affirmed identity to boundary refinement. Since either judgement can fail, trials and postchecking precede guarded feedback.

Because future checks depend on history, QIC's \textbf{Protected Identity Codebook (PIC)} maintains trusted, recent and diverse references.

Our key contributions are as follows:
\begin{itemize}
  \item We introduce \textbf{QIRTrack}, preserving quality--identity relationships for selective verification and recovery to restore error awareness, interrupt propagation and protect future evidence.
  \item We define \textbf{confident drift} and analyse error initiation, propagation and awareness across architectures. Internal-layer and state-fork analyses reveal boundary failures and feedback dependencies, motivating selective correction.
  \item Experiments show that BQP enables earlier intervention, QIC improves recovery, and PIC maintains higher-quality, complementary references with lower subsequent onset and recurrence in policy comparisons.
  \item QIRTrack improves ARTrackV2, OSTrack and SUTrack~\cite{Chen2025SUTrack} across GOT-10k, LaSOT and TrackingNet. It applies to both autoregressive and non-autoregressive trackers.
\end{itemize}

\begin{figure}[t]
  \centering
  \includegraphics[width=\textwidth]{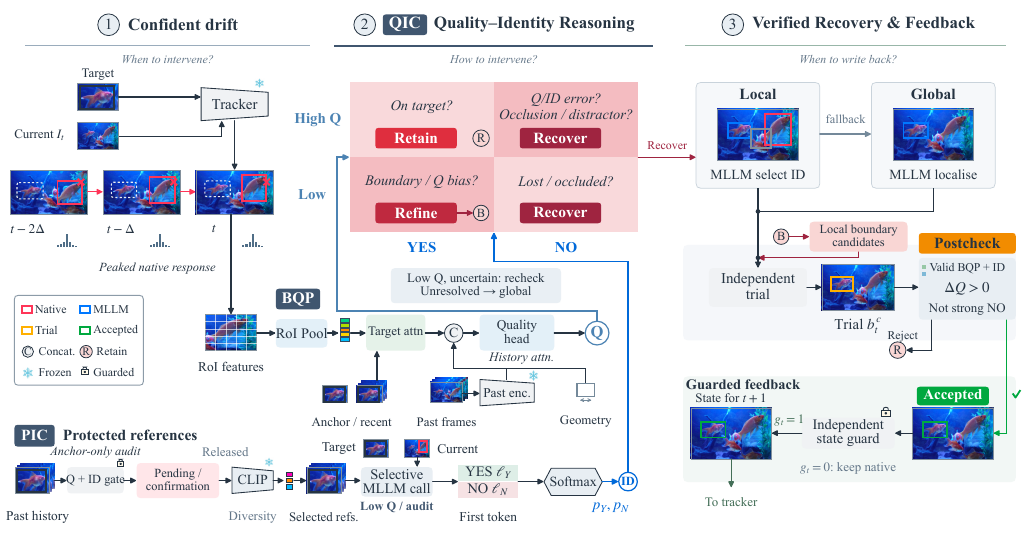}
  \caption{QIRTrack model overview. Separate quality and identity evidence guide refinement or recovery; trials and postchecking validate proposed corrections. PIC protects future references, while an independent online guard $g_t$ controls state feedback. Boxes illustrate the mechanisms.}
  \label{fig:qirtrack_overview}
\end{figure}

\section{Related Work}
\label{sec:related}

\noindent\textbf{Visual object tracking.}
Visual trackers combine appearance matching and temporal prediction. OSTrack learns target--search relations through joint visual modelling~\cite{Ye2022OSTrack}, while SeqTrack autoregressively generates bounding-box coordinate sequences~\cite{Chen2023SeqTrack} and ARTrackV2 models trajectory and appearance evolution~\cite{Bai2024ARTrackV2}. Native certainty need not establish identity~\cite{Wang2025SOIBench}. IoU-Net~\cite{Jiang2018IoUNet} estimates localisation confidence; QIRTrack pairs quality with identity evidence for verification and recovery.

\noindent\textbf{Vision and language tracking.}
Language assists reference updates and localisation through different query strategies: DUTrack~\cite{Li2025DUTrack} reacts to changes, ReasoningTrack~\cite{Wang2025ReasoningTrack} updates descriptions periodically, and VPTracker~\cite{Wang2025VPTracker} localises every frame. Periodic queries can miss failure onset, whereas per-frame localisation repeatedly incurs inference. Evidence interpretation also differs: ChatTracker~\cite{Sun2024ChatTracker} verifies grounded proposals, MSRTrack~\cite{Shen2026MSRTrack} combines motion and semantics, and ACTrack~\cite{Cai2026ACTrack} arbitrates matching--motion conflict. Binary verification underlies YesTrack~\cite{Hu2026YesTrack} for referring multi-object tracking. Since agreement certifies neither identity nor boundaries, QIRTrack preserves the separate meanings of estimated overlap and first-frame identity when choosing recovery actions.

\noindent\textbf{Tracking recovery and drift mitigation.}
Recovery uses learned update decisions in LTMU~\cite{Dai2020LTMU}, target re-detection in Siam R-CNN~\cite{Voigtlaender2020SiamRCNN}, distractor-aware candidate association in KeepTrack~\cite{Mayer2021KeepTrack} or temporal priors in DTPTrack~\cite{Huang2026DTPTrack}. Re-detection reconnects target observations after local failure, while candidate association and reliable temporal priors help preserve continuity across frames. Dual-Agent~\cite{Bundele2026DualAgent} couples failure verification with gated semantic recovery. QIRTrack separately tests trial quality gain and identity rejection, then guards feedback and references. Thus proposing a box does not suffice for replacement or future-state updates, a distinction tested by routing, candidate and reference controls (Sec.~\ref{sec:exp_ablation}).

\section{Method}
\label{sec:method}
QIRTrack preserves quality--identity relationships to detect and correct errors beyond native confidence (Fig.~\ref{fig:qirtrack_overview}). Our error-process study (Sec.~\ref{sec:exp_error_process}) motivates validating corrections and protecting the evidence used for future decisions.

\subsection{Problem Formulation}
\label{sec:method_interface}\label{sec:method_task}
Given frames $I_{0:T}$ and initial box $b_0$, the tracker predicts $b_t^r$ from prior state. We assess quality and identity separately:
\begin{equation}
\label{eq:evidence}
\begin{aligned}
e_t(b)&=\bigl(Q_t(b),S_t(b)\bigr),\\
a_t&=\rho_t\bigl(e_t(b_t^r);\mathcal B_t\bigr).
\end{aligned}
\end{equation}
Unlike native response strength or concentration, $Q$ estimates target IoU and $S$ assesses identity. Under budget $\mathcal B_t$, $\rho_t$ selects retention, refinement or recovery. Positive identity need not imply a tight box, nor low quality a different instance. Averaging would obscure these relationships and possible estimator failures, which require verification. Unqueried, uncertain and invalid states remain distinct, with further checks before acceptance and feedback.

\subsection{QIRTrack Framework}
\subsubsection{Quality Prediction}
\label{sec:method_quality}
Because concentrated responses can conceal drift, BQP estimates overlap from visual, causal trajectory and geometry cues:
\begin{equation}
\label{eq:quality}
Q_t(b)=\sum_{j=0}^{49}\frac{j}{49}\pi_{t,j}(b),\qquad
\pi_t=\operatorname{softmax}(z_t).
\end{equation}
The 50-support logits $z_t$ provide a common IoU scale for querying and candidate comparison.

Precise region-of-interest (RoI) pooling~\cite{Jiang2018IoUNet} extracts interior, context and ring tokens. Context and ring tokens expose surrounding distractors and boundary misalignment that interior appearance alone may conceal. Self-attention compares appearances; cross-attention to initial and eligible recent templates tests target correspondence. Source/age embeddings and learned-query pooling yield $v_t(b)$, while relative coordinates and valid-region fraction form $\gamma_t(b)$.

To resolve current-match ambiguity, a frozen encoder combines past appearance, responses and normalised box changes. Current-to-past attention yields causal $h_t(b)$; an MLP fuses $(v_t+\gamma_t,h_t,\gamma_t)$, each 128-dimensional. BQP thus tests correspondence and temporal plausibility before querying. Its visual templates remain independent of PIC (ablations: Sec.~\ref{sec:exp_ablation}).

\subsubsection{Verification and Recovery}
\label{sec:method_verification}\label{sec:method_recovery}

\noindent\textbf{Selective evidence acquisition.}
Low quality ($Q_t^r<\tau_Q$) triggers verification. Subject to eligibility and budget, anchor-only audits also check high-$Q$ raw boxes every 90 frames, allowing an identity rejection to enter H/N (frequency controls: Suppl. Sec.~I).

\noindent\textbf{Identity scores.}
Inspired by YesTrack~\cite{Hu2026YesTrack}, we query initial-target identity using ordered images and stage prompts $\mathcal D_t$. First-position logits $z_v=f_\theta(\mathcal D_t)_v$ over vocabulary $\mathcal V$ give canonical scores for $Y=\texttt{YES}$ and $N=\texttt{NO}$:
\begin{equation}
\label{eq:identity_logprobs}
\ell_a=\frac{z_a}{\tau}-\log\sum_{v\in\mathcal V}e^{z_v/\tau},
\quad a\in\{Y,N\},\quad\tau=1.
\end{equation}
With $m=\max(\ell_Y,\ell_N)$, conditional normalisation gives
\begin{equation}
\label{eq:semantic}
p_Y=\frac{e^{\ell_Y-m}}{e^{\ell_Y-m}+e^{\ell_N-m}},\quad
p_N=1-p_Y.
\end{equation}
One-token replies define $S_t(b)$ as Y at $p_Y\geq0.7$, N at $p_N\geq0.7$, and U otherwise. Scores are conditional and uncalibrated; invalid replies forbid acceptance and reference admission.

\noindent\textbf{Candidate generation and prompts.}
Table~\ref{tab:intervention_cases} specifies hypotheses, actions and prompts. Tight and context crops preserve target granularity, while role/time labels distinguish current views from history. Anchor-only audits avoid self-endorsement.
\begin{table}[!htb]
\centering
\caption{Evidence-guided intervention. H/L: $Q\geq\tau_Q$/$Q<\tau_Q$; Y/N/U: positive/negative/uncertain identity. Hypothesised causes and abbreviated prompts (blank: no query). All replacements require postchecking; full prompts: Suppl. Sec.~B.}
\label{tab:intervention_cases}
\begin{tabular}{@{}>{\raggedright\arraybackslash}p{.13\columnwidth}>{\raggedright\arraybackslash}p{.21\columnwidth}>{\raggedright\arraybackslash}p{.24\columnwidth}>{\raggedright\arraybackslash\ttfamily}p{.25\columnwidth}@{}}
\toprule
State & Hypothesis & Action & \textnormal{Prompt} \\
\midrule
H/Y & On target & Retain & \\
H/N & $Q$/ID error; occlusion; loss; distractor & Local ID; global fallback & ID/reject\newline box/abs. \\
L/Y & Size/shift; $Q$ bias & Refine; trial; postcheck & Same ID? \\
L/N & Lost/wrong target & Local ID; global fallback & ID/reject\newline box/abs. \\
U & Unresolved ID & Low $Q$: recheck, then global; high $Q$: retain & Low Q:\newline history;\newline same ID? \\
\bottomrule
\end{tabular}
\end{table}

For low $Q$/YES, local boundary candidates undergo independent trials and postchecking. Recovery candidates use ARTrackV2 marginals/shifts or clipped, deduplicated OSTrack/SUTrack axis shifts. The MLLM selects one or rejects all; native selection retains the original box. Global prompts request presence and tight normalised boxes with soft search priors. Invalid seeds forbid replacement.

\noindent\textbf{Independent trials and acceptance.}
To test improvement, each seed initialises a frozen tracker trial from the pre-frame state. Trials share past context but isolate buffers and recompute current features in their own crop, preserving the native fallback and avoiding reliance on a potentially misplaced native crop. Postchecking uses the clipped trial's marked frame, crop and causal references:
\begin{equation}
\label{eq:accept}
A_t=\mathbf1[V_t\land Q_t^c>Q_t^r\land p_N^c<0.7],
\end{equation}
Here, $Q_t^r=Q_t(b_t^r)$ and $Q_t^c=Q_t(b_t^c)$ score native/trial boxes; $V_t$ requires valid geometry, quality and binary scores. Quality gain permits valid uncertainty but not strong identity rejection or invalid replies; rejection retains $b_t^r$.

\subsubsection{References and Feedback}
\label{sec:method_pic}

\noindent\textbf{Trust before recency.}
Recent-only references can repeat drift or appearances, misleading future verification. PIC stores crops, times, quality and anchor evidence around an immutable anchor, caching frozen CLIP~\cite{Radford2021CLIP} embeddings only on updates. Admission requires $Q_t^r\geq0.8$ and two positive anchor-only confirmations at least 90 frames apart, independently of audit spacing. Only released, active past entries are readable. Similarity alone cannot establish identity, since diverse references may still depict distractors. Admission therefore precedes retrieval within the trusted pool.

For readable pool $\mathcal A_t$ and unit embeddings $\hat z_i$, distance $d(i,j)=1-\hat z_i^\top\hat z_j$ guides retrieval. Starting with the latest two entries in $\mathcal R$, we greedily add two representatives:
\begin{equation}
\label{eq:reference_diversity}
i^*=\operatorname*{arg\,max}_{i\in\mathcal A_t\setminus\mathcal R}
\min_{j\in\mathcal R\cup\{0\}}d(i,j),
\end{equation}
Here $0$ is the anchor. Union with the latest four yields at most six deduplicated chronological references, adding complementary appearances to a recent majority.

\noindent\textbf{Protected feedback.}
Identity conflicts freeze PIC access. Anchor checks invalidate confirmed suspect entries and dependants; separated confirmations resume access. One negative does not invalidate all history. Acceptance concerns the current output, whereas feedback affects future predictions. A separate binary guard $g_t$ therefore controls the feedback box $\bar b_t$:
\begin{equation}
\label{eq:feedback}
\bar b_t=\begin{cases}b_t^c,&A_tg_t=1,\\b_t^r,&\text{otherwise}.\end{cases}
\end{equation}
Without ground truth (GT), unresolved reference--MLLM conflicts block feedback until separated anchor confirmations restore permission. When $A_t=1,g_t=0$, only output changes. Commit copies only box state, excluding templates and trial buffers. PIC, BQP history and output-crop context stay separate. Controls test contamination and propagation (Secs.~\ref{sec:exp_ablation},~\ref{sec:exp_main}).

\subsection{Training and Inference}
\label{sec:method_implementation}

\noindent\textbf{Paired quality supervision.}
Querying needs absolute quality; replacement needs relative improvement. We train BQP adaptation, attention, geometry and quality layers, freezing the tracker, CLIP, MLLM and native-quality pretrained past encoder. Native boxes pair with refinement, local or global trials, sharing past context but retaining separate current features. Their GT IoUs $y^r,y^c$ supervise training only.

For $u_j=j/49$, $r=49y$, $l=\lfloor r\rfloor$ and $\delta=r-l$, soft labels $w_j(y)$ place $1-\delta,\delta$ at $l,\min(l+1,49)$. With $F_j=\sum_{k=0}^{j}\pi_k$,
\begin{equation}
\label{eq:absolute_quality_loss}
\begin{aligned}
\mathcal L_{\rm abs}(\pi,y)
={}&-\sum_jw_j(y)\log\pi_j\\
&+\frac{1}{49}\sum_j\bigl(F_j-\mathbf1[y\leq u_j]\bigr)^2\\
&+\operatorname{SmoothL}_{1,0.1}(Q-y).
\end{aligned}
\end{equation}
Cross-entropy preserves soft labels, the continuous ranked probability score (CRPS)~\cite{Gneiting2007ScoringRules} respects support order, and regression aligns expected IoU. Relative supervision adds
\begin{equation}
\label{eq:quality_training}
\begin{aligned}
\mathcal L={}&\tfrac12\sum_{b\in\{r,c\}}
\mathcal L_{\rm abs}(\pi^b,y^b)\\
&+10\operatorname{SmoothL}_{1,1}
\bigl[(Q^c-Q^r)-(y^c-y^r)\bigr],
\end{aligned}
\end{equation}
The smooth $L_1$ subscripts denote transitions. Relative supervision limits reversed replacement decisions; absolute supervision preserves the querying scale. The shared estimator supplies gain without a separate head.

\noindent\textbf{Efficient optimisation.}
Caching, paired batching and gradient-free past encoding reduce repeated forwards and activations. Sampling balances identities, quality, gains and sources within each split, preventing videos or easy boxes from dominating. We exclude invalid labels; AdamW~\cite{Loshchilov2019AdamW} settings and natural-distribution selection appear in Suppl. Sec.~A.2.

\noindent\textbf{Online inference.}
ARTrackV2 supplies coordinate distributions; OSTrack/SUTrack encode response maps, reusing BQP and QIC/PIC rules with tracker-specific weights (Suppl. Sec.~A.1). Algorithm~\ref{alg:qirtrack} uses tracker state $x$, PIC memory $M$ and features $F$. Absent trials set $A=0$; only $A=g=1$ permits box-state commit.
\begin{algorithm}[H]
\caption{QIRTrack online inference}\label{alg:qirtrack}
\begingroup
\begin{algorithmic}[1]
\Require Frames $I_{0:T}$, initial box $b_0$, quality threshold $\tau_Q$
\State $(x_0,M)\gets\operatorname{Init}(I_0,b_0)$
\For{$t=1,\ldots,T$}
\State $x^-\gets x_{t-1}$; $(b^r,F^r,x^r)\gets\operatorname{Track}(I_t,x^-)$
\State $Q^r\gets\operatorname{BQP}(F^r)$; $S\gets\operatorname{QueryID}(Q^r,\tau_Q,t,M)$
\State $(b^c,F^c)\gets\operatorname{TrialIfSeed}(I_t,x^-,Q^r,\tau_Q,S)$
\State $A\gets\operatorname{PostcheckAccept}(b^c,F^c,Q^r)$
\State $(M,g)\gets\operatorname{Protect}(M,Q^r,S)$
\State $b_t^f\gets\operatorname{Select}(A,b^c,b^r)$
\State $x_t\gets x^r$; \textbf{if} $Ag=1$: $x_t.\mathrm{box}\gets b^c$
\EndFor
\State \Return $b_{1:T}^f$
\end{algorithmic}\endgroup
\end{algorithm}

\section{Experiments}\label{sec:experiments}
We first examine how errors arise and persist, then test whether external evidence improves awareness, recovery and future references, and at what semantic cost.

\subsection{Evaluation Setup}\label{sec:exp_protocol}
For each tracker, we train separate BQP models on the official training splits of GOT-10k~\cite{Huang2021GOT10k}, LaSOT~\cite{Fan2019LaSOT} and TrackingNet~\cite{Muller2018TrackingNet}, then evaluate on the full benchmark test sets. Qwen3-VL-4B-Instruct~\cite{Bai2025Qwen3VL,QwenTeam2025Qwen3VL4BInstruct} is frozen across ARTrackV2 Base-256-seq, OSTrack-384 and SUTrack-L384 (RGB). Our experiments run on a single NVIDIA A800 GPU. Training and inference settings appear in Suppl. Sec.~A.

\subsection{Confident Drift Analysis}
\label{sec:exp_diagnosis}\label{sec:exp_qualitative}
\begin{figure}[t]
  \centering
  \includegraphics[width=.57\linewidth,height=.69\textheight,keepaspectratio]{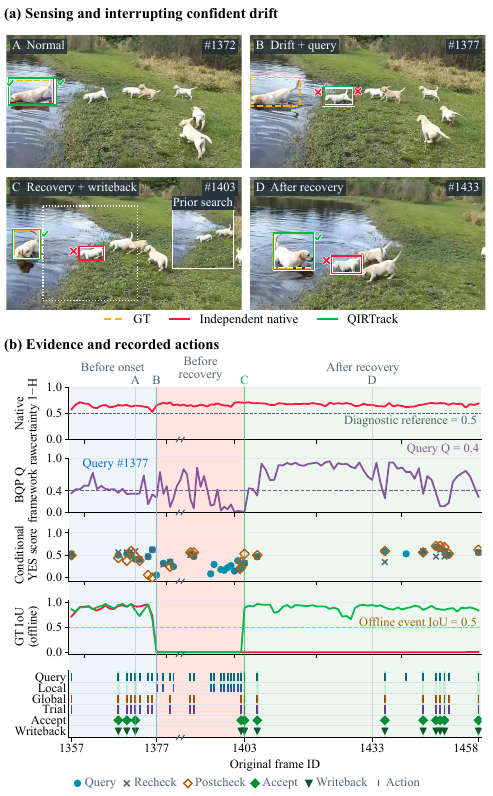}
  \caption{Sensing and interrupting confident drift. (a) Tracking before and after recovery; the dotted box marks the prior search region. (b) Aligned evidence and actions.}
  \label{fig:drift_cases}
\end{figure}

In Fig.~\ref{fig:drift_cases}, native certainty remains high at drift onset, when BQP triggers a query. The verified correction restores sustained tracking beyond the prior search region.

\noindent\textbf{Native certainty.}
ARTrackV2 uses normalised coordinate entropy, excluding command/padding logits:
\begin{equation}
\label{eq:native_entropy}
H_t=-\frac{1}{4}\sum_{k=1}^{4}\frac{1}{\log K_k}
\sum_{j=1}^{K_k}p_{t,k,j}\log p_{t,k,j},
\end{equation}
Here $p_{t,k}=\operatorname{softmax}(L_{t,k})$ over $K_k$ valid coordinate bins. For OSTrack/SUTrack, $R_t$ is the unwindowed response on the full grid $\Omega$, with $|\Omega|=24\times24=576$:
\begin{equation}
\label{eq:response_certainty}
\begin{aligned}
c_t&=\max_{u\in\Omega}R_t(u),\quad \widetilde R_t(u)=\max(R_t(u),10^{-12}),\\
q_t(u)&=\frac{\widetilde R_t(u)}{\sum_{v\in\Omega}\widetilde R_t(v)},\quad
H_t^{\rm map}=-\frac{\sum_{u\in\Omega}q_t(u)\log q_t(u)}{\log|\Omega|}.
\end{aligned}
\end{equation}
The grid includes padding and candidate-elimination cells; clipping makes all-zero maps uniform. Neither strength $c_t$ nor concentration $1-H_t^{\rm map}$ establishes identity or accuracy.

\noindent\textbf{Event construction.}
On ARTrackV2 training trajectories, nested low-IoU/low-entropy intervals start with three consecutive low frames, independently of BQP, using strict GT IoU/native entropy thresholds of 0.5/0.5. Bounded short peaks are permitted; invalid gaps split events (Suppl. Secs.~D.1/G.1). This inventory contains 65,124 events averaging 20.20 frames, reaching 3,452 and covering 38.31\% of low-IoU errors. LaSOT events average 37.73 frames versus 14.33/18.18 on GOT-10k/TrackingNet, motivating its use for mechanism ablations. These events distinguish confident drift from uncertain failure without assuming distractor locks.

\subsection{Error Processes}
\label{sec:exp_error_process}

We study native trajectories over 674,791 valid LaSOT test frames, defining persistent errors as three consecutive GT IoU $<0.5$ frames and onsets as correct-to-error transitions.

\noindent\textbf{Initiation and awareness.}
At 93.92--99.61\% of onsets, at least 90\% of GT remains inside search, so search escape is not the usual starting point. Native entropy with tracker-specific thresholds (84 calibration, 196 evaluation videos) misses entire events: 40.39/67.09/36.09\% for ARTrackV2/OSTrack/SUTrack. We therefore examine how retained target evidence can coexist with confident errors.

\begin{figure}[!htb]
  \centering
  \includegraphics[width=.86\linewidth,height=.69\textheight,keepaspectratio]{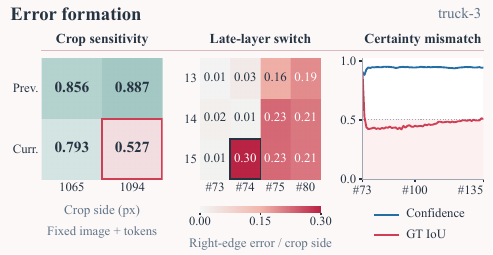}
  \caption{Internal readout at error onset in \emph{truck-3}. Crop geometry alters confident boundary predictions. Left: IoU by previous/current crop centre (rows) and side length (columns), fixing image \#74 and tokens. Middle: shared-head right-edge error/crop side. Right: native certainty versus GT IoU.}
  \label{fig:internal_error_formation}
\end{figure}

\noindent\textbf{Confident boundary errors.}
In ARTrackV2, changing crop geometry with image and history tokens fixed switches the dominant late-layer boundary prediction (Fig.~\ref{fig:internal_error_formation}). Three boundaries remain accurate while one shifts: spatial readout can fail without an identity switch. Thus identity evidence alone cannot establish box quality.

\noindent\textbf{Propagation through feedback.}
To test whether errors propagate through feedback, we apply the same perturbed box as output only or feedback; only feedback sustains the small initial error. In a separate history perturbation, fixing subsequent crops to the native trajectory removes nearly all divergence. Box state therefore couples search geometry with crop-relative history encoding. Mixed effects of history resets favour selective state repair over clearing useful memory.

\subsection{Tracking and Recovery}\label{sec:exp_main}\label{sec:exp_transfer}

Beyond the benchmark gains in Table~\ref{tab:tracking_results}, we test whether corrections interrupt persistent errors.

\noindent\textbf{Recovery and propagation.}
On 4,054 fixed native ARTrackV2-B256 confident drift (CD) events on LaSOT (uninterrupted GT IoU/entropy $<0.5$), CD Drop---the reduction in core error frames relative to native---is 18.22\% (95\% CI: 13.36--23.50\%; Table~\ref{tab:drift_recovery}). Across valid frames, errors fall by 9.07\% (14,104 frames) relative to native tracking. Successful-event median delays from native onset are nine/six frames for native/QIRTrack; jointly recovered events recover 6.244 frames earlier on average.
\begin{table}[!t]
\centering
\caption{Tracking performance on GOT-10k, LaSOT and TrackingNet. Baseline accuracy and FPS are source-reported. Our FPS includes MLLM waiting: total LaSOT frames / online time. Blue: ours.}
\label{tab:tracking_results}
\setlength{\tabcolsep}{5.6pt}
\begin{tabular}{@{}lrrrrrrrrrr@{}}
\toprule
\multirow{2}{*}{Method} & \multicolumn{3}{c}{GOT-10k (\%) $\uparrow$} & \multicolumn{3}{c}{LaSOT (\%) $\uparrow$} & \multicolumn{3}{c}{TrackingNet (\%) $\uparrow$} & \multirow{2}{*}{FPS $\uparrow$}\\
\cmidrule(lr){2-4}\cmidrule(lr){5-7}\cmidrule(lr){8-10}
& AO & SR.5 & SR.75 & AUC & $P_{\mathrm{norm}}$ & P & AUC & $P_{\mathrm{norm}}$ & P &  \\
\midrule
ARTrackV2-B256~\cite{Bai2024ARTrackV2} & 75.9 & 85.4 & 72.7 & 71.6 & 80.2 & 77.2 & 84.9 & 89.3 & 84.5 & 94 \\
\textbf{QIRTrack (AR-B256)} & \cellcolor{resultblue}\textbf{77.6} & \cellcolor{resultblue}\textbf{87.5} & \cellcolor{resultblue}\textbf{74.4} & \cellcolor{resultblue}\textbf{73.3} & \cellcolor{resultblue}\textbf{82.0} & \cellcolor{resultblue}\textbf{79.5} & \cellcolor{resultblue}\textbf{86.4} & \cellcolor{resultblue}\textbf{90.7} & \cellcolor{resultblue}\textbf{86.3} & \multicolumn{1}{>{\columncolor{resultblue}[\tabcolsep][0pt]}r@{}}{15.9} \\
OSTrack-B384~\cite{Ye2022OSTrack} & 73.7 & 83.2 & 70.8 & 71.1 & 81.1 & 77.6 & 83.9 & 88.5 & 83.2 & 58.1 \\
\textbf{QIRTrack (OS-B384)} & \cellcolor{resultblue}\textbf{74.8} & \cellcolor{resultblue}\textbf{85.3} & \cellcolor{resultblue}\textbf{72.6} & \cellcolor{resultblue}\textbf{72.4} & \cellcolor{resultblue}\textbf{82.4} & \cellcolor{resultblue}\textbf{79.1} & \cellcolor{resultblue}\textbf{85.1} & \cellcolor{resultblue}\textbf{90.0} & \cellcolor{resultblue}\textbf{84.7} & \multicolumn{1}{>{\columncolor{resultblue}[\tabcolsep][0pt]}r@{}}{13.9} \\
SUTrack-L384~\cite{Chen2025SUTrack} & 81.5 & 89.5 & 83.3 & 75.2 & 84.9 & 83.2 & 87.7 & 91.7 & 88.7 & 12 \\
\textbf{QIRTrack (SU-L384)} & \cellcolor{resultblue}\textbf{82.5} & \cellcolor{resultblue}\textbf{90.7} & \cellcolor{resultblue}\textbf{84.2} & \cellcolor{resultblue}\textbf{76.3} & \cellcolor{resultblue}\textbf{85.9} & \cellcolor{resultblue}\textbf{84.5} & \cellcolor{resultblue}\textbf{88.5} & \cellcolor{resultblue}\textbf{92.3} & \cellcolor{resultblue}\textbf{89.6} & \multicolumn{1}{>{\columncolor{resultblue}[\tabcolsep][0pt]}r@{}}{8.1} \\
\midrule
\multicolumn{11}{@{}l}{\textbf{Semantic trackers}}\\
ChatTracker-L~\cite{Sun2024ChatTracker} & -- & -- & -- & 74.1 & 83.8 & 81.2 & 86.1 & 90.3  & 86.0 & -- \\
ReasoningTrack-3B~\cite{Wang2025ReasoningTrack} & 77.8 & 88.5 & 77.0 & -- & -- & -- & -- & --  & -- & 15.6 \\
MSRTrack-L384~\cite{Shen2026MSRTrack} & -- & -- & -- & 78.7 & 88.6 & 87.7 & 87.9 & --  & -- & 10.3 \\
DUTrack-256~\cite{Li2025DUTrack} & 76.7 & -- & -- & 73.0 & 83.8 & 81.1 & -- & -- & -- & 43.5 \\
\bottomrule
\end{tabular}
\end{table}
\begin{table}[!t]
\centering
\caption{Fixed-event recovery (\%). Rec.: recovered/fixed events (three consecutive valid IoU $\geq0.5$ frames); Harm: newly incorrect/native-correct outside-core frames; Delay: successful-event median from onset (frames). Protocol: Suppl. Sec.~D.2.}
\label{tab:drift_recovery}
\begin{tabular}{@{}lrrrr@{}}
\toprule
Tracker & CD Drop $\uparrow$ & Rec. $\uparrow$ & Delay $\downarrow$ & Harm $\downarrow$\\
\midrule
AR-B256 & 18.22 & 55.20 & 6 & 2.34 \\
OS-B384 & 15.05 & 59.70 & 10 & 1.97 \\
SU-L384 & 14.03 & 50.82 & 7 & 0.76 \\
\bottomrule
\end{tabular}
\end{table}

\begin{figure}[!htb]
  \centering
  \includegraphics[width=.79\linewidth,height=.69\textheight,keepaspectratio]{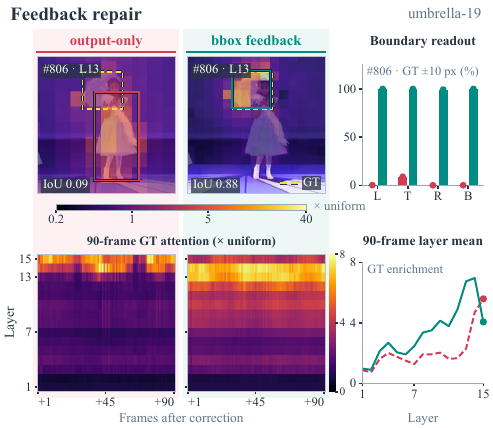}
  \caption{Internal changes during recovery in \emph{umbrella-19}. With the same correction at \#805, feedback alters layer attention and restores boundary readout, illustrating sustained localisation through state repair. Boundary readout is probability within ten pixels of GT. Attention is relative to uniform; lower panels show 90-frame GT-area-normalised enrichment and its layer-wise mean.}
  \label{fig:internal_feedback_repair}
\end{figure}

\noindent\textbf{How feedback sustains recovery.}
Across 87 events with accurate accepted boxes and permitted writeback, feedback adds 0.0766 mean IoU over 90 frames versus output-only (95\% CI: 0.0349--0.1251). Figure~\ref{fig:internal_feedback_repair} isolates bbox feedback in ARTrackV2 using identical prefixes and corrections, without further MLLM calls. Both crops fully cover GT, yet feedback restores accurate boundary readout. Layer-wise changes, including weaker final-layer attention, suggest that recovery depends on how spatial evidence is used.

\subsection{Reliability of External Evidence}\label{sec:exp_predictor}
BQP's absolute errors affect querying, whereas relative errors can reverse candidate replacement decisions (Suppl. Sec.~E). We define bad/good boxes by GT IoU $<0.4$/$\geq0.5$, excluding intermediate cases, and measure
\begin{equation}
\label{eq:trigger_metrics}
\mathrm{Recall}=\frac{TP}{TP+FN},\quad
\mathrm{FPR}=\frac{FP}{FP+TN}.
\end{equation}
At $Q<0.4$, pooled pre-recovery boxes from framework trajectories across 280 LaSOT test sequences give 71.16\% recall, 3.71\% FPR and 76.33\% F1 (Suppl. Sec.~G.5). On the same pre-intervention raw boxes of 32 QIRTrack sequences, BQP's error AUROC is 0.917 versus 0.717 for coordinate entropy and 0.734 for ARTrackV2's native learned confidence score, showing additional risk information. For ARTrackV2-B256 on 32 complete LaSOT sequences, Full gains 15.03/7.84/9.67 percentage points in query coverage over native entropy/periodic/random under a common root-query budget. First-query medians among queried events are 2 versus 4.5/48/29 frames (Suppl. Sec.~H). Coverage and delay jointly assess detection reach and responsiveness.

\noindent\textbf{Verification and audits.}
Removing audits in a separate 28-sequence control raises outside-event harm from 0.5114\% to 4.5670\% and slightly lowers AUC, supporting checks beyond low-$Q$ queries. Only 1.53\% of Temporal replies are decisive, motivating uncertainty and selective escalation (Suppl. Secs.~D.3/H).

\subsection{Ablation Studies}\label{sec:exp_ablation}

\noindent\textbf{BQP and error awareness.}
At equal training steps, full BQP improves both MAE and ranking (Table~\ref{tab:bqp_input_main}), consistent with geometry constraining extent and history resolving appearance ambiguity. Longer training improves both further; native-box recall reaches 81.40\% at 2.02\% FPR on these samples.
\begin{table}[!htb]
\centering
\caption{BQP input ablations on LaSOT. $r/c$: native/candidate boxes (188/1,050); Rank: pooled ordering accuracy on 700 pairs (\%), ties scoring 0.5.}
\label{tab:bqp_input_main}
\begin{tabular}{@{}lrrr@{}}
\toprule
Input & MAE$_r$ $\downarrow$ & MAE$_c$ $\downarrow$ & Rank $\uparrow$\\
\midrule
Visual only (4k steps) & 0.2481 & 0.2397 & 52.86 \\
No history (4k steps) & 0.2474 & 0.2427 & 52.14 \\
No geometry (4k steps) & 0.2029 & 0.2125 & 51.71 \\
Full BQP (4k steps) & \cellcolor{resultblue!40}0.1858 & \cellcolor{resultblue!40}0.1908 & \multicolumn{1}{>{\columncolor{resultblue!40}[\tabcolsep][0pt]}r@{}}{55.86} \\
\textbf{Full BQP (64k steps)} & \cellcolor{resultblue}\textbf{0.0769} & \cellcolor{resultblue}\textbf{0.1129} & \multicolumn{1}{>{\columncolor{resultblue}[\tabcolsep][0pt]}r@{}}{\textbf{70.57}} \\
\bottomrule
\end{tabular}
\end{table}

\noindent\textbf{Recovery and structured decisions.}
Tracker trials improve direct MLLM boxes by 0.24326 mean IoU and 36.81 percentage points in success at IoU $\geq0.5$ (S@.5), improving 67.8\% of cases. Semantic coordinates therefore work better as refinement seeds than final boxes. At equal trial budgets, semantic guidance exceeds uniform visual global search by 0.1916 current IoU and 0.2244 over subsequent 30-frame windows. The sequence-macro window gain is 0.2131 (95\% CI: 0.1501--0.2776), supporting semantic guidance beyond search expansion alone.

With shared evidence models and candidate-generation rules, fusion uses $F_\lambda(b)=\lambda Q_t(b)+(1-\lambda)p_Y(b)$ ($\lambda=0.75$) only for initial post-query routing. See Suppl. Sec.~D.3.
Controls use 32 LaSOT sequences with severe, frequent CD and low native accuracy, under a soft cap of 128 logical calls per sequence. CD Drop refers to this subset. With triggering, candidate-checking, history and feedback rules fixed, QIC improves accuracy and CD Drop with fewer calls (Table~\ref{tab:evidence_controls}), supporting relational decisions over either signal alone.
\begin{table}[!t]
\centering
\caption{Routing on 32 CD-heavy LaSOT sequences. Calls include cache hits; settings and eight controls: Suppl. Sec.~D.3.}
\label{tab:evidence_controls}
\label{tab:trigger_budget}
\begin{tabular}{@{}lrrr@{}}
\toprule
Routing rule & AUC\% $\uparrow$ & CD Drop\% $\uparrow$ & Calls $\downarrow$\\
\midrule
Quality-only & 57.870 & 11.790 & 3,928 \\
Identity-only & 58.707 & 16.974 & 3,881 \\
Fusion & 58.117 & 13.093 & 3,935 \\
\textbf{Full/QIC} & \cellcolor{resultblue}\textbf{60.877} & \cellcolor{resultblue}\textbf{20.144} & \multicolumn{1}{>{\columncolor{resultblue}[\tabcolsep][0pt]}r@{}}{\textbf{3,796}} \\
\bottomrule
\end{tabular}
\end{table}
On the same subset, Full exceeds output-only by 3.111 AUC points, supporting persistent state repair. Removing the candidate identity veto loses 1.700 points and increases severe-harm frames from 1,793 to 2,675. Here severe harm means an IoU decrease exceeding 0.1 relative to native tracking; quality gain alone cannot ensure a safe correction.

\noindent\textbf{Interpreting the quadrants.}
On LaSOT, 96.98\% of H/Y queries have IoU $\geq0.5$, whereas 91.30\% of L/N queries fall below 0.5 and 68.02\% have zero overlap. L/Y combines underestimation (52.47\%) and partial overlap (39.12\%); H/N has higher error risk than H/Y (25.16\% versus 3.02\%), yet retains 76.06\% mean GT coverage. Thus agreement distinguishes accurate tracking from severe failure, whereas disagreement warrants further verification: H/N need not indicate a distractor lock. Quadrant prompts improve raw MLLM IoU by 0.01955 over generic prompts on 126 GT-valid pairs, supporting hypothesis-guided localisation before trial refinement.

\begin{table}[!t]
\centering
\caption{PIC after CD recovery on LaSOT. Onsets: per 1,000 correct at-risk frames; $R_k$ and $T$: Kaplan--Meier~\cite{Kaplan1958Meier} recurrence (\%) by frame $k$ and median recurrence time (frames).}
\label{tab:pic_reinitiation}
\begin{tabular}{@{}lrrrr@{}}
\toprule
Policy & Onsets $\downarrow$ & $R_{30}$ $\downarrow$ & $R_{90}$ $\downarrow$ & $T$ $\uparrow$\\
\midrule
FIFO & 5.499 & 43.06 & 65.42 & 41\\
\textbf{PIC} & \textbf{3.278} & \textbf{36.35} & \textbf{60.58} & \textbf{49} \\
\bottomrule
\end{tabular}
\end{table}

\noindent\textbf{Reference quality and feedback.}
With matched admission and reference counts, PIC has a 40.39\% lower onset rate and later recurrence than FIFO, each evaluated after its own recoveries (Table~\ref{tab:pic_reinitiation}). Complementary trusted appearances help resolve future identity ambiguity beyond recency alone (quality/diversity comparisons: Suppl. Sec.~E).

\subsection{Efficiency and Robustness}\label{sec:exp_cost}
\begin{figure}[H]
  \centering
  \includegraphics[width=.76\linewidth,height=.69\textheight,keepaspectratio]{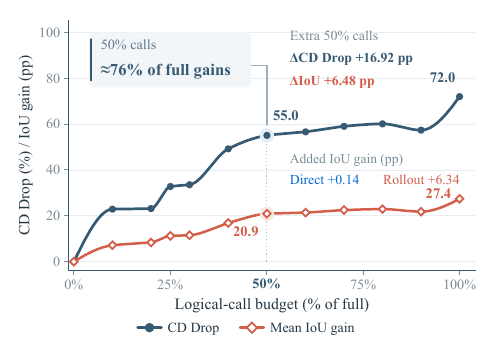}
  \caption{Cost of repairing confident drift. Tracking continues after budget exhaustion. Beyond half budget, Direct is full-run final $-$ raw IoU; Rollout is the residual full-run raw $-$ half-run final IoU, both normalised over all valid frames.}
  \label{fig:budget_cd_tradeoff}
\end{figure}

The uncapped 280-sequence LaSOT run uses 183,684 logical calls (656.0/sequence; 132,813 requests, 50,871 cache hits), gaining 1.6501 mean IoU points. On 12 sequences, gains beyond half budget chiefly reflect subsequent tracking rather than immediate corrections (Fig.~\ref{fig:budget_cd_tradeoff}). This residual includes search and reference changes, with feedback and PIC tested separately (Sec.~\ref{sec:exp_main}; Table~\ref{tab:pic_reinitiation}).
Including request waiting, ARTrackV2-B256 runtime on LaSOT comprises tracking/features (16.9\%), BQP inference (4.0\%), QIC decisions (0.2\%), PIC (5.4\%), CLIP (1.0\%), trials (0.5\%), MLLM waiting (64.0\%) and other operations (8.0\%); details appear in Suppl. Sec.~I. Semantic recovery adds latency, correlated evidence errors can evade verification, and deployment requires tracker-specific interfaces and quality training.
\label{sec:exp_sensitivity}

\section{Conclusion}\label{sec:conclusion}
In this work, we introduce QIRTrack to mitigate confident drift through external verification and recovery. Its core design preserves quality--identity relationships, allowing agreement and conflict to guide intervention while verifying corrections before feedback. Experiments show accuracy gains across three trackers and three benchmarks, with reduced confident drift on LaSOT. Further analyses show sustained recovery with verified feedback and lower subsequent recurrence with protected references. QIRTrack thus demonstrates the value of coupling error awareness with selective state repair to improve current localisation and future verification.

\section*{LLM Usage Statement}
The authors provided the research ideas, methodology, training design and model architecture, and retain responsibility for the entire submission. OpenAI Codex and GPT-5.6 Sol assisted language polishing, grammar and terminology checks, and the development and revision of manuscript prose from author-provided research materials. They also supported literature searches, code and figure preparation, colour selection, and discussions of training efficiency. QIRTrack uses Qwen3-VL-4B-Instruct~\cite{QwenTeam2025Qwen3VL4BInstruct} for semantic verification and recovery (Sec.~\ref{sec:method}).

\FloatBarrier
\bibliographystyle{plainnat}
\bibliography{main}

\clearpage
\renewcommand{\thealgorithm}{S\arabic{algorithm}}
\renewcommand{\thetable}{S\arabic{table}}
\renewcommand{\thefigure}{S\arabic{figure}}
\renewcommand{\theHalgorithm}{supp.\arabic{algorithm}}
\renewcommand{\theHtable}{supp.\arabic{table}}
\renewcommand{\theHfigure}{supp.\arabic{figure}}
\setcounter{algorithm}{0}
\setcounter{table}{0}
\setcounter{figure}{0}
\appendix
\section{Implementation and Training Details}
Sections A--C give implementation, training, prompts and complete algorithms. Sections D--F specify metrics and extended controls. Section G provides event statistics, evaluation scopes, qualitative cases and detection denominators. Sections H--I cover query scheduling and computational cost.

\subsection{Tracker interfaces and candidate trials}
ARTrackV2-B256-seq-Full uses search/template resolutions 256/128 and 768-channel features. OSTrack-384 and SUTrack-L384 use their native response maps. Their response adapters encode $24\times24$ maps using $3\times3$ convolution (one to 16 channels), GELU, adaptive $4\times4$ pooling, a 256-to-128 projection and layer normalisation. BQP representations are 128-dimensional, with 50 IoU supports and a 16-observation causal window. History attention uses only its strictly past slots, excluding the current observation and masking unavailable history. Shared architecture does not imply shared fitted weights across trackers. Tracker predictions, native confidence and estimated IoU remain distinct quantities.

The main comparisons use ARTrackV2-B256-seq-Full, OSTrack-B384 and SUTrack-L384, with a separate BQP for each tracker and benchmark. The main experiments use a single NVIDIA A800 GPU. The main comparison table combines published baseline results with our QIRTrack measurements.

ARTrackV2 local trials use search factor five. Global recovery doubles the area of the tight proposal before a factor-three tracker trial. The MLLM postcheck instead views a factor-five crop centred on the clipped trial box; this display crop is not the trial feature input. OSTrack/SUTrack local proposals shift the native box along four axes by $0.15$ of its width/height, then clip and deduplicate them with the native proposal. ARTrackV2 also uses coordinate-marginal proposals.

\paragraph{Boundary refinement with affirmed identity.}
Low quality with decisive YES calls for boundary refinement rather than identity recovery. Local boundary candidates initialise independent tracker trials, and the same quality-gain and identity postcheck used for recovery determines whether a trial replaces the raw box. If no valid improving trial passes, the raw box is retained. Negative identity instead invokes local candidate selection with global fallback; valid low-quality uncertainty can escalate to global recovery after temporal verification.

Trials branch from complete pre-frame tracker state with separate mutable buffers and their own current features. Quality comparisons share identical strictly past context. Rejected trials restore the native branch; accepted feedback changes box state only, leaving appearance templates and trial buffers unchanged. Such transactions must be adapted to each tracker's actual state interface.

\paragraph{Three distinct histories.}
The tracker retains its native temporal state; BQP reads causal observation features; PIC supplies released identity images to the MLLM. These stores have different roles and update rules. A trial recomputes current features while retaining the same strictly past BQP context as the raw-box evaluation. PIC admission does not replace BQP's visual-template selection, and an accepted box does not copy the trial's appearance state into the tracker. This separation lets a correction move the next search region without importing unverified trial memory.

\paragraph{BQP computation.}
Precise RoI pooling extracts a $4\times4$ interior, $6\times6$ context at 1.75 times the box side length, and a context ring with the interior masked. Projected tokens receive region embeddings, followed by four-head self-attention and cross-attention to initial and eligible recent visual templates. Learned-query pooling produces a 128-dimensional current representation. A five-component geometry vector (four relative coordinates and valid-region fraction) is mapped to 128 dimensions. Current-to-past attention aggregates frozen causal representations. Following the main formulation, the head concatenates $(v+\gamma,h,\gamma)$, giving 384 dimensions; the quality head maps $384\to256\to128\to50$ with GELU, layer normalisation and dropout 0.1. Its 50 support locations are $j/49$, including zero and one. The same estimator scores raw and trial boxes.

\subsection{Sampling and optimisation}
For each tracker and benchmark, we train a separate BQP on the corresponding official training split of GOT-10k~\cite{Huang2021GOT10k}, LaSOT~\cite{Fan2019LaSOT} or TrackingNet~\cite{Muller2018TrackingNet}. Frozen native rollouts and actual local/global trials yield paired current inputs and shared causal past. GT IoU is used for supervision and offline evaluation. We mask invalid geometry and missing features.

Before paired training, a randomly initialised native-box quality model learns appearance/\allowbreak response/\allowbreak motion representations for 4,000 updates with the absolute IoU objective on the corresponding training split. Its frame encoder is then frozen and reused to encode strictly past observations; current adaptation and candidate-quality layers learn the paired objective. The budgets in Table~\ref{tab:supp_training_steps} count paired-stage updates in addition to this pretraining.

Within each training split, sampling balances sequence identities, causal windows and trial sources, with sequence caps preventing long videos from dominating. Native-IoU strata have width 0.2; gain strata are below $-0.05$, within $\pm0.05$ and above $0.05$. Empty strata fall back to valid samples. Cached frozen features, paired batching and gradient-free past encoding reduce repeated forwards and activation storage. Where a selection partition is defined, its natural-distribution evaluation measures false triggers separately from enriched training.

Native-quality batches draw four frames from each of four sequences; paired batches contain eight pairs. AdamW uses learning rate $3\times10^{-4}$, weight decay $10^{-4}$ and gradient clipping norm one. The main input ablation compares all input variants after 4,000 paired-stage updates and also reports full BQP after 64,000, separating input contributions from additional optimisation. Budgets count optimiser updates rather than video epochs.
\begin{table}[t]
\centering
\caption{Paired-stage BQP training updates. Each model additionally uses 4k native-quality pretraining updates. Input ablations requiring retraining use 4k paired updates.}
\label{tab:supp_training_steps}
\begin{tabular}{@{}lrrr@{}}
\toprule
Tracker & GOT-10k & LaSOT & TrackingNet\\
\midrule
ARTrackV2-B256 & 16k & 64k & 16k\\
OSTrack-B384 & 8k & 8k & 8k\\
SUTrack-L384 & 8k & 8k & 8k\\
\bottomrule
\end{tabular}
\end{table}

\subsection{Scheduling, references and request settings}
The quality trigger is $Q<0.4$, and decisive YES/NO requires conditional probability at least 0.7. Short and temporal checks use 3 and 10 observations. In the reported experiments, anchor-only audits are scheduled every 90 frames, subject to the controller's eligibility and budget constraints. PIC admission separately requires quality at least 0.8 and two positive anchor-only confirmations at least 90 frames apart. This confirmation gap is independent of audit spacing. Only released, active, strictly past references are readable.

The immutable first-frame anchor defines instance and granularity. CLIP~\cite{Radford2021CLIP} encodes entries only when PIC is updated; retrieval reuses cached unit embeddings rather than re-encoding every frame. CLIP diversity does not certify identity. Confirmed historical conflicts invalidate suspect entries and dependants; unresolved conflicts freeze access and may block feedback without cancelling an accepted current output.

Pending entries cannot enter either the recent or representative retrieval view. Historical re-audits keep the original frame and box identifiers, so a current rejection prompts inspection of relevant past evidence rather than automatically invalidating every reference.

\paragraph{CLIP encoding and display crops.}
We use the frozen CLIP ViT-B/32 image encoder through Hugging Face \texttt{CLIPModel} and \texttt{CLIPProcessor}, running on the CPU. Its 512-dimensional image embeddings are L2-normalised. Given an RGB image and an original-image $xywh$ box, we take a tight interior crop with top-left coordinates rounded up and bottom-right coordinates rounded down, clipped to the image. Crops with visible-area fraction below 0.5 or either dimension below two pixels are not encoded. OpenCV bilinear interpolation stretches valid crops to $384\times384$; CLIPProcessor then applies bicubic resizing and centre cropping to $224\times224$, followed by channel normalisation with
\[
\begin{aligned}
\mu&=(0.48145466,\,0.4578275,\,0.40821073),\\
\sigma&=(0.26862954,\,0.26130258,\,0.27577711).
\end{aligned}
\]
This pipeline uses stretching rather than letterboxing. MLLM historical display images are separate factor-two context crops resized to $160\times160$; they are not the tight CLIP crops.

\paragraph{Storage and eviction.}
The immutable anchor is stored separately. The recent queue holds four records; active and pending appearance pools each hold at most eight modes, with at most 16 support records per mode. Cosine similarity of at least 0.95 merges appearances; this is a grouping criterion rather than identity approval. A mode requires at least two valid confirmations separated by 90 frames before release. The recent queue and each mode retain their newest records. When a mode pool is full, the mode with the oldest most-recent support is evicted, breaking ties by mode identifier. A record is removed from the active record store when neither the recent queue nor any mode references it.

Retrieval forms the union of the latest four readable records and four representatives (latest two plus two greedily selected for max--min distance from the anchor and selected references). At least the latest two overlap, giving at most six historical images, excluding the anchor and ordinary recent evidence. Exact crop hashes remove duplicates and frame identifiers determine the final order. Frozen memory supplies no trusted historical images.

We use frozen Qwen3-VL-4B-Instruct~\cite{Bai2025Qwen3VL,QwenTeam2025Qwen3VL4BInstruct}. Binary token verification is inspired by YesTrack~\cite{Hu2026YesTrack}. Binary identity requests use temperature one, one output token and canonical YES/NO log-probabilities at the first generated position. Local/global structured requests use temperature zero, disabled thinking and respective limits of 128/256 output tokens. Missing canonical scores, malformed JSON, truncation and transport failures are retained as failures rather than repaired using GT. The conditional binary normalisation is performed once; sampled text and self-reported confidence do not replace logits.

\paragraph{Reply validity and uncertainty.}
Binary requests require both canonical scores at the same first-token position. Their normalised probabilities must be finite, lie in $[0,1]$ and sum to one. A valid response below both 0.7 decision thresholds is uncertain; missing scores are invalid. The sampled label does not override these scores. Local selection accepts only an identifier in the displayed gallery or \texttt{REJECT\_ALL}; global localisation requires the prescribed presence flag and a geometrically valid full-frame box. Thus a successful request transport, an informative identity judgement and an acceptable replacement are separate outcomes.

\paragraph{Feedback-guard state.}
The guard is separate from current-box acceptance. An unresolved conflict between reference evidence and an actual MLLM rejection ($p_N\geq0.7$) freezes historical reads/admissions and sets $g_t=0$. Reference similarity alone does not establish identity. Anchor-only re-audits test suspect historical entries; a confirmed negative invalidates that entry and its dependants, without declaring all history wrong. Rollback restores reference memory, not tracker weights, templates or past outputs.
\begin{table}[!htb]
\centering
\caption{Reference protection and feedback. Missing, invalid or uncertain replies do not restore permission. Budget exhaustion leaves the frozen state unchanged. Acceptance still follows the main paper's separate postcheck rule.}
\label{tab:supp_guard_states}
\begin{tabular}{@{}p{.20\columnwidth}p{.46\columnwidth}p{.23\columnwidth}@{}}
\toprule
State & Evidence/transition & Effect\\
\midrule
Readable & No unresolved conflict & $g_t=1$\\
Frozen & Reference affirmation versus MLLM NO & Anchor only; $g_t=0$\\
Re-audit & Historical anchor NO & Invalidate dependencies; stay frozen\\
Restore & Two fresh anchor YES confirmations, $Q\geq0.8$, at least 90 frames apart & Resume clean references; $g_t=1$\\
\bottomrule
\end{tabular}
\end{table}
Restoration opens a new evidence epoch and retains the invalidation and request ledgers. The confirmation gap requires support at two separated times. A new unresolved conflict freezes access and feedback again.

\section{Complete Prompt Specifications}
The prompts share a common instruction and use task-specific text for each stage. Each request labels its images with their roles and frame identifiers and includes optional references when available.

\subsection{Shared instruction and image roles}
\begin{quote}\ttfamily\small\raggedright
Follow the target instance specified by ANCHOR\_CONTEXT and ANCHOR\_TARGET in the first frame. Preserve its original identity and granularity: another instance of the same category, a nearby object or a target part is not the original target. Image labels identify the role, frame and marked box. PAST and RELEASED\_REFERENCE images are earlier observations, not additional current views. Historical predictions may be wrong; they do not override the anchor. Use the requested current images to assess the marked instance. Follow the task's output format exactly, without explanations or additional fields.
\end{quote}
Each image is preceded by its role and actual frame identifier. Anchor context/tight crops identify the initial target. Current full/search views identify the box under evaluation. Short/temporal history and released PIC references retain their real time order. Neither model quality scores nor GT identity/IoU labels are supplied as semantic truth.

\subsection{Current identity verification}
Inputs are anchor context/tight crops, the current full frame with the native box marked, the current search crop, short causal observations and available released PIC references.
\begin{quote}\ttfamily\small\raggedright
TASK: CURRENT IDENTITY. Decide whether the instance in the marked current box is the original anchor target. Judge instance identity rather than box tightness: a loose or shifted boundary alone does not imply another identity. Similar appearance or plausible motion alone does not establish identity. Consider possible occlusion, absence and similar distractors. Answer exactly YES or NO, with no other text.
\end{quote}
Both canonical logits are read even when the sampled token is one label. Scores below both decisive thresholds remain uncertain; the prompt does not manufacture a third token or turn an unqueried frame into YES.

\subsection{Anchor-only audit and historical re-audit}
Current anchor audits use the initial anchor and marked current full/search views, omitting recent history and codebook references to prevent self-endorsement.
\begin{quote}\ttfamily\small\raggedright
TASK: ANCHOR-ONLY AUDIT. Compare the marked current instance directly with the first-frame anchor target. No intervening prediction is identity evidence in this request. Is the marked current instance the same original target, at the same granularity? Answer exactly YES or NO.
\end{quote}
For a historical entry, the original past frame and its original marked box replace the current view; this request is explicitly historical rather than a relabelled current frame.
\begin{quote}\ttfamily\small\raggedright
TASK: HISTORICAL RE-AUDIT. The marked PAST box is an earlier prediction under review. Compare it with the original anchor. Does that marked past box refer to the same target instance and granularity? Do not use the disputed history to confirm itself. Answer exactly YES or NO.
\end{quote}

\subsection{Temporal verification}
Inputs retain the anchor and current views and add the longer causal window and available released references.
\begin{quote}\ttfamily\small\raggedright
TASK: TEMPORAL IDENTITY RECHECK. The current identity decision was uncertain. Use the labelled earlier observations and released references to resolve whether the marked CURRENT instance is the original anchor target. Earlier boxes can contain drift; use temporal evidence without treating repetition as proof. The target may be occluded or absent. Answer exactly YES or NO.
\end{quote}
Continued valid uncertainty permits the controller's global-recovery branch. Invalid replies do not become positive identity evidence.

\subsection{Local candidate selection}
Inputs are anchor context/tight crops, the clean current full frame and a gallery of labelled candidate crops. This selection request does not include a historical image list. C0 denotes the native proposal; other identifiers denote actual generated candidates.
\begin{quote}\ttfamily\small\raggedright
TASK: LOCAL CANDIDATE SELECTION. The native prediction may have lost the target through occlusion, absence or a similar distractor. From the supplied gallery, select the candidate corresponding to the original anchor instance. Use only a displayed identifier. If none provides the target, select REJECT\_ALL. Do not generate coordinates or invent candidates. Return only a JSON object with key selection and value C0, another displayed candidate identifier, or REJECT\_ALL.
\end{quote}
C0 preserves the native output. A non-native selection is a trial seed; it is not an accepted correction. Rejection/failure can lead to global recovery subject to budget.

\subsection{Global recovery}
Inputs include anchor context/tight crops, a clean full frame, the same frame with the native search boundary marked, search detail and eligible causal references.
\begin{quote}\ttfamily\small\raggedright
TASK: GLOBAL RECOVERY. Locate the original anchor target anywhere in the current full frame. The shown search boundary is a soft location hint, not a restriction; the target may lie outside it. Distinguish the target from similar distractors and preserve the initial granularity. Return only JSON with target\_present and bbox\_xywh\_norm. If present, set target\_present to true and give a tight box as [x,y,width,height], normalised to the complete current frame. If absent, set target\_present to false and return [0,0,0,0]. Do not guess a box from history when the target is not visible.
\end{quote}
Valid present boxes initialise independent trials; invalid/absent results do not authorise replacement. Search-boundary images do not change the full-frame coordinate convention.

\subsection{Trial postcheck and boundary refinement}
Postchecks use the marked clipped trial box in the full frame, a crop centred on that box, anchor images and eligible causal references.
\begin{quote}\ttfamily\small\raggedright
TASK: TRIAL IDENTITY POSTCHECK. The marked box is a tracker trial initialised by a proposal; the proposal itself is not proof of success. Does the instance in this trial box match the original anchor target and granularity? Use the current views and labelled references. Answer exactly YES or NO.
\end{quote}
Low-quality/affirmed-identity cases generate local boundary candidates for independent trials. In the recovery routes, a selected local candidate or valid global proposal supplies the seed. Both routes undergo the postcheck above. Only a trial satisfying the quality-gain and identity acceptance rule replaces the native box; otherwise the native box is retained. Quality/identity conflicts suggest hypotheses, not ground-truth diagnoses.

\section{Complete Online Algorithm}
Algorithm~\ref{alg:full_online} expands the main paper's conditional helper calls. Algorithm~\ref{alg:full_proposal} makes identity routing and seed generation explicit. All calls check the remaining request budget, retain actual failures and use no online GT.
\begin{algorithm}[!t]
\caption{QIRTrack complete outer loop}\label{alg:full_online}
\begingroup
\begin{algorithmic}[1]
\Require Frames $I_{0:T}$, box $b_0$, budgets $\mathcal B$, threshold $\tau_Q$
\State $(x_0,M)\gets\operatorname{Init}(I_0,b_0)$
\For{$t=1,\ldots,T$}
\State $x^-\gets\operatorname{Snapshot}(x_{t-1})$
\State $(b^r,F^r,x^r)\gets\operatorname{Track}(I_t,x^-)$
\State $Q^r\gets\operatorname{BQP}(F^r)$; $A\gets0$; $S\gets\varnothing$
\State $b_t^f\gets b^r$; $x_t\gets x^r$
\If{$\operatorname{QueryEligible}(Q^r,\tau_Q,t,\mathcal B)$}
\State $S\gets\operatorname{Verify}(b^r,M)$
\If{$Q^r<\tau_Q$ and $S$ is valid uncertain}
\State $S\gets\operatorname{TemporalIfBudget}(b^r,M)$
\EndIf
\EndIf
\State $s\gets\operatorname{RouteSeed}(Q^r,\tau_Q,S,I_t,M,\mathcal B)$
\If{$s$ is valid and non-native}
\State $(b^c,F^c,x^c)\gets\operatorname{IsolatedTrial}(I_t,x^-,s)$
\State $Q^c\gets\operatorname{BQP}(F^c)$
\State $(p_Y^c,p_N^c,V)\gets\operatorname{PostcheckIfBudget}(b^c,M)$
\State $A\gets\mathbf1[V\land Q^c>Q^r\land p_N^c<0.7]$
\EndIf
\State $(M,g)\gets\operatorname{ProtectAndUpdate}(M,Q^r,S)$
\If{$A=1$}
\State $b_t^f\gets b^c$
\If{$g=1$}
\State $x_t.\mathrm{box}\gets b^c$
\EndIf
\EndIf
\State $\operatorname{AssertNativeIsolation}(x^r)$
\EndFor
\State \Return $b_{1:T}^f$
\end{algorithmic}\endgroup
\end{algorithm}

\begin{algorithm}[!t]
\caption{Evidence routing and proposal generation}\label{alg:full_proposal}
\begingroup
\begin{algorithmic}[1]
\Require Quality $Q$, threshold $\tau_Q$, identity $S$, frame, references, budget
\If{$S$ is unqueried or invalid}
\State \Return no seed
\ElsIf{$S$ is YES and $Q<\tau_Q$}
\State \Return $\operatorname{LocalBoundarySeedIfBudget}()$
\ElsIf{$S$ is YES}
\State \Return native
\ElsIf{$S$ is NO}
\State $c\gets\operatorname{LocalSelectIfBudget}()$
\If{$c=\mathrm{C0}$}
\State \Return native
\ElsIf{$c$ is a valid candidate identifier}
\State \Return $\operatorname{CandidateSeed}(c)$
\Else
\State \Return $\operatorname{GlobalIfBudget}()$
\EndIf
\ElsIf{$Q<\tau_Q$}
\State \Return $\operatorname{GlobalIfBudget}()$
\Else
\State \Return native
\EndIf
\end{algorithmic}
\endgroup
\end{algorithm}
RouteSeed returns a local boundary-refinement seed for L/Y, or a semantically selected local proposal/global seed for identity recovery. H/Y retains the native box. Candidate generation does not itself accept a box. Budget exhaustion or an unavailable postcheck leaves acceptance false. Geometric validity, finite quality and valid canonical scores are all required. ProtectAndUpdate includes pending admission, separated confirmation, released-reference selection, conflict freezing, anchor-only re-audit, dependency invalidation and clean-memory restoration. These actions do not turn an unqueried/invalid semantic result into evidence. The guard controls box feedback separately from accepted current output.

\paragraph{Acceptance and feedback contract.}
Let $x^r$ be the state after the native forward pass. If $A_t=0$, both the reported box and continuing state remain native. If $A_t=1$ but $g_t=0$, the current output is $b_t^c$ while the continuing state remains $x^r$. Only $A_t=g_t=1$ copies the candidate box into $x^r$. In particular, $g_t$ is an online permission flag, not ground truth. No branch rewrites previously emitted boxes or changes the frozen network parameters.

The acceptance rule lets quality gains carry a candidate through a valid uncertain postcheck. Strong NO or an invalid reply keeps the raw output. The reference guard separately protects future tracking from unresolved identity conflicts.

\section{Additional Evaluation Protocols}
\subsection{Event indexing and temporal effects}
Geometric analyses use offline GT overlap and visibility annotations. They do not treat MLLM replies or overlap alone as identity truth. Sequence-level intervals accompany paired comparisons.

Event extraction uses offline GT IoU and native entropy, never BQP output, with strict 0.5/0.5 thresholds. Both low-IoU parent and low-entropy child intervals begin with three consecutive low frames. An interval of length $\ell$ permits $\lfloor0.2\ell\rfloor$ peak frames, with at most $\min(10,\lfloor0.2\ell\rfloor)$ consecutive peaks. Invalid gaps are not bridged. Each parent interval retains up to 30 pre-onset frames; child intervals inherit this starting point and can therefore have longer prelude histories. These histories are excluded from counts. Duration and capture rates distinguish core frames with allowed peaks, low-IoU frames inside cores, and frames satisfying both thresholds individually. Attribute groups may overlap. Frozen native events cannot be used to reset the online tracker or force intervention times.

The prevalence inventory contains 40,586 sequences and 18,383,832 valid frames. Its 65,124 events span 18,798 sequences and 1,315,564 core frames, including bounded peaks. Core low-IoU frames number 1,243,091 of 3,244,682 total errors (38.31\%); requiring each counted frame also to satisfy the low-entropy threshold gives 1,159,000 (35.72\%). LaSOT/GOT-10k/TrackingNet have 6.36/0.22/1.86 events per video, respectively; differing video lengths mean these are not frame-normalised incidence rates.

\paragraph{Event-definition sensitivity.}
Table~\ref{tab:event_definition_sensitivity} varies the strict GT IoU threshold $a$ and normalised native-entropy threshold $b$ on the same reference trajectories. $D_a$ counts all valid frames with IoU $<a$; $N$ counts unique such frames inside selected event cores, and $J$ additionally requires that the counted frame itself has entropy $<b$. Thus $N$ can include permitted entropy peaks, whereas $J$ cannot. Across $a=0.3/0.4/0.5$, $D_a=2{,}234{,}087/2{,}650{,}109/3{,}244{,}682$. Higher thresholds admit more events; this selection effect neither demonstrates recovery nor changes the main 0.5/0.5 definition. Overlapping variants must not be pooled as independent cases.
\begin{table}[t]
\centering
\caption{Sensitivity of event indexing to offline thresholds. Counts use the same training-side native trajectories and bounded-peak rules as the main analysis; prelude frames are excluded. These are measured event statistics, not QIRTrack recovery results.}
\label{tab:event_definition_sensitivity}
\begin{tabular}{@{}rrrrrrr@{}}
\toprule
$a$ & $b$ & Events & Sequences & $N$ & $J$ & $N/D_a$ (\%)\\
\midrule
0.3 & 0.3 & 3,441 & 1,745 & 56,615 & 51,887 & 2.53\\
0.3 & 0.4 & 16,692 & 7,463 & 325,632 & 301,390 & 14.58\\
0.3 & 0.5 & 35,266 & 13,075 & 755,788 & 703,918 & 33.83\\
0.3 & 0.6 & 51,267 & 16,354 & 1,256,623 & 1,179,922 & 56.25\\
\midrule
0.4 & 0.3 & 4,671 & 2,384 & 68,542 & 62,918 & 2.59\\
0.4 & 0.4 & 22,576 & 9,471 & 401,347 & 371,857 & 15.14\\
0.4 & 0.5 & 46,529 & 15,649 & 939,209 & 874,798 & 35.44\\
0.4 & 0.6 & 64,819 & 18,724 & 1,557,219 & 1,460,454 & 58.76\\
\midrule
0.5 & 0.3 & 6,959 & 3,425 & 91,473 & 84,115 & 2.82\\
0.5 & 0.4 & 32,924 & 12,305 & 533,432 & 495,560 & 16.44\\
0.5 & 0.5 & 65,124 & 18,798 & 1,243,091 & 1,159,000 & 38.31\\
0.5 & 0.6 & 84,639 & 21,534 & 2,026,020 & 1,900,142 & 62.44\\
\bottomrule
\end{tabular}
\end{table}

Single-intervention comparisons share a correction and disable later calls, isolating its effect on future tracking. Separate matched-trial search controls test whether semantic centres add value beyond increased spatial coverage.

\subsection{Recovery and harm metric conventions}
Native event cores are fixed before intervention; online runs start at frame one without forced queries or resets. Frame statistics use their union, while recovery statistics retain individual events. Invalid GT frames are excluded and break recovery streaks.

\textbf{Recovery and delay.} For event $[s_e,e_e]$, recovery requires three consecutive valid frames at IoU $\geq0.5$ by $\min(T,e_e+15)$. Rec. is the percentage of fixed events satisfying this condition; reported Delay is the successful-event median from onset to the first qualifying frame. Both native and QIRTrack trajectories use the same event origins, recovery criterion and evaluation windows. First-query delay instead measures onset to the first actual identity-verification request and includes queried events only.

\paragraph{Recovery on LaSOT.}
The ARTrackV2 Base-256-seq comparison covers 280 LaSOT test sequences and 674,791 valid non-initialisation frames. Its recovery index fixes maximal runs of at least three consecutive native frames with both GT IoU $<0.5$ and entropy $<0.5$: 4,054 events across 226 sequences and 127,465 core frames. Both trajectories are scored on these indices.

QIRTrack recovers 2,238/4,054 events (55.20\%) under the three-frame rule. Both successful-event medians use the native event onset and summarise the recoveries of their respective trajectories. On events recovered by both methods, the mean framework-minus-native delay is $-6.244$ frames.

Core errors decrease by 23,230 (18.2246\%; 2,000 sequence-bootstrap replicates, 95\% CI 13.3596--23.4974\%). Across all valid frames, QIRTrack removes 14,104 errors, a 9.0675\% reduction relative to the native error count (a 2.0901-percentage-point decrease over 674,791 valid frames). Outside-core harm is 2.33685\%. The fixed cores are unchanged between methods; CD Drop measures error-frame reduction within them, not a change in re-indexed event counts.

On LaSOT, OSTrack/SUTrack achieve core-error reductions of 15.05/14.03\%, recovery rates of 59.70/50.82\%, median recovery delays of 10/7 frames and harm rates of 1.97/0.76\%, respectively. The positive reductions extend the fixed-event recovery evidence to both non-autoregressive trackers.

\textbf{Error reduction and harm.} In the union of valid event-core frames, let $E_r,E_f$ count native and QIRTrack IoU $<0.5$. Drop is $100(E_r-E_f)/E_r$, allowing negative values. Outside those cores, let $G$ be valid frames on which the matched native tracker has IoU $\geq0.5$. Harm is $100\,|\{t\in G:\mathrm{IoU}_f(t)<0.5\}|/|G|$. Empty denominators are N/A, never zero. Frame rates pool unique frames; event rates average events. Paired sequence-cluster bootstrap intervals accompany comparisons, grouping TrackingNet clips by source video when available.

\textbf{Severe intervention harm.} Counts include valid paired frames with $\mathrm{IoU}_f(t)-\mathrm{IoU}_r(t)<-0.1$, independently of native correctness. This intervention-loss count differs from the outside-core Harm percentage and the native-error criterion.

\subsection{Identity reliability and routing controls}
Table~\ref{tab:identity_roles} shows where binary verification calls are spent. Short verification accounts for the largest share of the four stages. The main paper's Temporal decisiveness rate of 1.53\% measures replies that meet either identity threshold among Temporal replies. The controller keeps valid inconclusive replies in the uncertain state so that routing can use the quality evidence.
\begin{table}[t]
\centering
\caption{Logical call shares across four MLLM verification stages. Shares use the combined Short, Temporal, anchor-audit and postcheck calls as the denominator.}
\label{tab:identity_roles}
\begin{tabular}{@{}lr@{}}
\toprule
Stage & Share (\%)\\
\midrule
Short & 49.37 \\
Temporal & 21.15 \\
Anchor audit & 2.22 \\
Postcheck & 27.26 \\
\bottomrule
\end{tabular}
\end{table}

Logical calls include cache hits, whereas physical requests count actual model invocations. The routing controls share a nominal logical-call cap; realised totals are reported rather than assumed equal.

\paragraph{Fixed scalar routing.}
The Fusion control in main Table~5 (\texttt{scalar075}) uses
\[
s=0.75Q_{\rm raw}+0.25p_{\rm YES},
\]
where $Q_{\rm raw}$ is BQP's predicted IoU for the raw box and $p_{\rm YES}$ is the MLLM's uncalibrated conditional YES probability, rather than a raw logit. After the first identity query, $s<0.60$ selects \texttt{high\_no} and its recovery branch; $0.60\leq s<0.65$ selects \texttt{uncertain}; and $s\geq0.65$ selects \texttt{high\_yes}, retaining the raw box. The shared uncertain branch rechecks low-quality boxes before possible global recovery and retains high-quality boxes. Only this post-query routing classification changes: triggers, candidate generation, independent trials, postchecking, history and feedback remain fixed. Entering recovery does not accept a replacement; the original candidate acceptance checks still apply.

The comparison uses these fixed Fusion settings throughout.

\paragraph{Single-signal routing.}
After a successful root identity request, Quality-only maps $Q_{\rm raw}<0.4$ to \texttt{high\_no} and $Q_{\rm raw}\geq0.4$ to \texttt{high\_yes}. Identity-only maps $p_N\geq0.7$ to \texttt{high\_no} and every other valid reply to \texttt{high\_yes}, including intermediate identity probabilities. Neither override has an uncertain interval. Quality-only retains the common MLLM request flow but ignores identity in this routing decision; it is not a system without MLLM calls. Invalid or failed replies follow the shared fallback instead of these successful-response overrides.

\paragraph{Why retain the evidence pair?}
Retaining both signals lets QIC select the type of intervention. For example, $(Q,p_Y)=(0.35,0.90)$ and $(0.55,0.30)$ both give $s=0.4875$ under the tested fusion rule. QIC uses boundary refinement for the L/Y case and identity recovery for the H/N case. Both routes then validate candidates before replacement.

\paragraph{Shared routing-control settings.}
The four routing rules use ARTrackV2-B256-seq and Qwen3-VL-4B-Instruct on the same 32 complete LaSOT sequences. BQP triggers at $Q_{\rm raw}<0.4$, periodic audits run every 90 frames, and candidate YES/NO thresholds are 0.7. All four rules share a soft cap of 128 logical calls per sequence, counting cache hits. Transactions already in progress may finish once the cap is reached. Table~5 reports the realised call totals.

\paragraph{Complete controls on difficult sequences.}
The eight-way comparison (Table~\ref{tab:supp_hard32_controls}) uses 32 LaSOT sequences selected for severe, frequent confident-drift events and low native performance. Recent FIFO shares reference admission and count with Full. Output-only disables feedback, and the quality-only candidate gate removes the identity veto while retaining quality checking.
\begin{table}[t]
\centering
\caption{Complete closed-loop controls on 32 difficult LaSOT sequences. AUC differences are in percentage points relative to Full. Logical calls include cache hits. Bold marks the best intervention result per metric.}
\label{tab:supp_hard32_controls}
\begin{tabular}{@{}lrrrrr@{}}
\toprule
Method & $\Delta$AUC $\uparrow$ & $P_{\mathrm{norm}}$\% $\uparrow$ & P\% $\uparrow$ & CD Drop\% $\uparrow$ & Calls $\downarrow$\\
\midrule
Native tracker & $-5.762$ & 61.695 & 56.262 & -- & 0\\
\midrule
\textbf{Full} & \cellcolor{resultblue}\textbf{0.000} & \cellcolor{resultblue}\textbf{67.923} & \cellcolor{resultblue}\textbf{62.226} & \cellcolor{resultblue}\textbf{20.144} & \multicolumn{1}{>{\columncolor{resultblue}[\tabcolsep][0pt]}r@{}}{\textbf{3,796}} \\
Fusion & $-2.760$ & 65.785 & 60.504 & 13.093 & 3,935\\
Quality-only & $-3.007$ & 65.854 & 60.518 & 11.790 & 3,928\\
Identity-only & $-2.170$ & 65.674 & 59.793 & 16.974 & 3,881\\
Same-admission FIFO & $-1.779$ & 66.019 & 60.485 & 14.983 & 3,902\\
Output-only & $-3.111$ & 64.572 & 59.014 & 12.607 & 3,911\\
Quality-only candidate gate & $-1.700$ & 66.282 & 60.724 & 15.692 & 3,896\\
\bottomrule
\end{tabular}
\end{table}

Relative to Fusion, Full gains 2.760 AUC points and 7.051 CD Drop points while making 139 fewer logical calls (3.53\%). It also outperforms both single-signal routes, indicating that retaining quality--identity relationships improves intervention selection without relying on more queries.

The other controls test decisions beyond routing. The gaps to same-admission FIFO and output-only support representative retrieval within the trusted pool and writing back verified corrections, respectively. The gap to the quality-only candidate gate shows the value of checking identity before replacement.

\subsection{Quadrant validity and prompt utility}
The LaSOT audit conditions on actual queries. H/L means $Q\geq0.4$/$Q<0.4$; Y/N requires conditional identity probability at least 0.7. Unqueried, uncertain and invalid states are not forced into a decisive quadrant. Offline GT measures localisation, not instance identity: coverage is intersection area divided by GT area, and underestimation means $Q<\mathrm{IoU}_{\rm GT}$.

Low $Q$ triggers verification, and periodic anchor-only audits extend coverage to eligible high-$Q$ predictions. Those audits can reveal H/N disagreement. QIC uses it as a cue to verify the box, and the downstream trial tests whether a candidate improves localisation.

For the paired prompt comparison, state assignments, images, chronological references, model, decoding and budgets are fixed. The generic prompt requests target presence and a tight normalised box; the guided prompt adds the relevant hypothesis. H/N allows quality or identity misestimation as well as occlusion, absence or distractors; L/Y suggests size or position errors; L/N prompts a wider target search. The model may reject these hypotheses. Boxes are scored before trial refinement, with malformed or missing boxes on target-present frames assigned zero IoU. The comparison contains 128 pairs across 48 sequences, of which 126 have valid GT. This paired prompt test measures raw proposal quality; the online controller additionally requires trial validation and postchecking.

\begin{table}[t]
\centering
\caption{Quadrant audit on LaSOT. IoU: framework raw-box mean before recovery; GT cov.: intersection/GT area; Bad: IoU $<0.5$; Under: $Q<$ GT IoU (last three in \%). H/L and Y/N denote recorded quality and decisive identity.}
\label{tab:supp_quadrant_audit}
\begin{tabular}{@{}lrrrrr@{}}
\toprule
State & Frames & IoU & GT cov. & Bad & Under\\
\midrule
H/N & 612 & 0.6270 & 76.06 & 25.16 & 48.37\\
H/Y & 2,553 & 0.8464 & 93.08 & 3.02 & 56.76\\
L/Y & 10,412 & 0.3342 & 60.37 & 69.01 & 52.47\\
L/N & 54,098 & 0.1008 & 21.12 & 91.30 & 19.93\\
\bottomrule
\end{tabular}
\end{table}
Agreement identifies two distinct localisation regimes. H/Y has high overlap and GT coverage, and 68.02\% of L/N boxes have zero overlap. In L/Y, partial overlap ($0<\mathrm{IoU}<0.5$) and quality underestimation account for 39.12\% and 52.47\%, respectively, and can occur together. H/N flags greater low-IoU risk than H/Y even though its boxes cover, on average, 76.06\% of GT. This combination illustrates why high-$Q$ audits can expose cases worth verifying. The routing comparison in Section D.3 evaluates the resulting intervention choices.

\begin{table}[t]
\centering
\caption{Paired raw MLLM localisation. Of 128 pairs across 48 sequences, $N=126$ have valid GT. S@.5 is success at IoU $\geq0.5$. Malformed outputs are counts.}
\label{tab:quadrant_validation}
\begin{tabular}{@{}lrrr@{}}
\toprule
Prompt & $N$ & S@.5 (\%) $\uparrow$ & Malformed $\downarrow$\\
\midrule
Generic & 126 & 8.73 & 2\\
Quadrant guided & 126 & 11.11 & 0\\
\bottomrule
\end{tabular}
\end{table}
Quadrant guidance improves mean seed IoU by 0.01955 and success by 2.38 percentage points. IoU rises in 49 pairs, falls in 27 and stays unchanged in 50. The controlled gain supports using quadrant hypotheses for coarse localisation. Independent trials and postchecks then test the resulting seeds.

\subsection{Mechanism and feedback controls}
These comparisons test how the controller turns evidence into reliable box updates. The routing arms share evidence models and proposal rules. Each arm then follows its own trajectory, capturing the downstream effects of its decisions.

\paragraph{Independent trials and semantic search.}
Using the same MLLM seed, independent tracker trials improve mean IoU by 0.24326 and success at IoU $\geq0.5$ (S@.5) by 36.81 percentage points. Trials improve/decrease/preserve IoU in 67.8/11.6/20.6\% of cases. Semantic coordinates thus provide useful seeds, while tracker localisation and postchecking remain necessary.

At equal trial budgets, semantic guidance gains 0.1916 current IoU over uniform visual global search on 251 valid events (139 improved, 41 decreased, 71 unchanged). Over 30-frame windows, the gain is 0.2244 on 254 valid events (157/45/52). The sequence-macro window gain is 0.2131, with a sequence-bootstrap 95\% interval of [0.1501,0.2776]. Table~\ref{tab:supp_search_extent} isolates search extent: enlarging the region or searching it uniformly reduces IoU relative to the native branch. The equal-budget comparison shows the value of directing the search, with the native branch available whenever trial validation rejects a proposal.

\begin{table}[t]
\centering
\caption{Search-range controls at equal trial budgets. Differences in current and 30-frame event-mean IoU relative to the native branch.}
\label{tab:supp_search_extent}
\begin{tabular}{@{}lrr@{}}
\toprule
Control & $\Delta$IoU $\uparrow$ & Future $\Delta$IoU $\uparrow$\\
\midrule
Native branch & 0.0000 & 0.0000\\
Enlarged search & $-0.2642$ & $-0.1308$\\
Uniform visual & $-0.3665$ & $-0.3008$\\
\bottomrule
\end{tabular}
\end{table}

\paragraph{Feedback after an accurate correction.}
At 87 accepted, accurate corrections with permitted writeback, paired continuations compare bbox feedback with output-only for 90 frames. Feedback improves mean IoU by 0.0766 (95\% CI: 0.0349--0.1251), reduces subsequent bad frames from 2,168 to 1,444 and reduces the proportion developing a new three-frame error from 58.62\% to 48.28\%. Among recurrent events, median onset time increases from eight to 28 frames. These paired continuations isolate persistence after a correct output; the protection controls below test the safeguards.

\paragraph{Candidate and feedback protection.}
On the same 32 difficult sequences as Table~\ref{tab:supp_hard32_controls}, bypassing candidate quality-gain and identity checks or disabling bbox feedback protection lowers AUC (Table~\ref{tab:supp_protection}). Postchecking tests whether a proposed replacement improves the present box; the separate guard determines whether it may influence future predictions.
\begin{table}[t]
\centering
\caption{Protection controls on 32 difficult sequences. AUC differences are in percentage points relative to Full. Drop is CD error-frame reduction (\%).}
\label{tab:supp_protection}
\begin{tabular}{@{}lrr@{}}
\toprule
Control & $\Delta$AUC $\uparrow$ & Drop $\uparrow$\\
\midrule
Full & \textbf{0.000} & \textbf{20.144}\\
No candidate postcheck & $-2.081$ & 14.486\\
No feedback guard & $-1.952$ & 18.727\\
\bottomrule
\end{tabular}
\end{table}

In a separate 28-sequence control, removing audits increases outside-event harm by 4.0556 percentage points and slightly lowers AUC. This comparison supports checking high-quality predictions as well as reacting to low quality.

\paragraph{PIC recurrence protocol.}
PIC and recent FIFO use the same LaSOT sequences, admission rules, reference count and nominal budget. For each policy, we measure recurrence after its own recoveries. Onsets are new correct-to-error transitions per 1,000 correctly tracked at-risk frames. Kaplan--Meier recurrence accounts for right censoring: $R_k$ is the probability of another error by frame $k$, and $T$ is the median time to recurrence. PIC gives lower onset and recurrence rates and later median recurrence under this comparison. Section E links these outcomes to the quality and appearance coverage of the retrieved references.

Specifically, $R_k=1-\prod_{u\leq k}(1-d_u/n_u)$, where $n_u$ is the number of episodes still at risk immediately before elapsed frame $u$ and $d_u$ is the number recurring then~\cite{Kaplan1958Meier}. Censored episodes contribute to the risk set only while observed. The median is the first elapsed frame at which $R_k\geq0.5$, rather than the median over recurrent episodes alone. This distinguishes the reported recurrence statistic from the successful-event recovery delay in Section D.2.

The recurrence comparison measures the effect associated with each reference policy over its full trajectory. The 87-event paired continuations isolate box feedback by holding the accepted correction and its prefix fixed.

\subsection{Error processes and internal readout}
\label{sec:supp_internal_process}
\paragraph{Search coverage at onset.}
The onset comparison in main Sec.~4.3 starts at the first of at least three consecutive valid frames with IoU $<0.5$, following a correctly tracked frame. We compute the fraction of GT area inside the search crop, using recorded crop geometry for ARTrackV2 and reconstructing it from each tracker's search factor and previous box for OSTrack and SUTrack. This measurement distinguishes loss of search coverage from localisation errors that start while the target is still inside the search region. Section F gives the separate native-entropy alert protocol.

\paragraph{Right-edge mode switch.}
In main Fig.~4 (\emph{truck-3}, image \#74), we project the intermediate coordinate tokens through the tracker's final coordinate head to compare the same right-edge distribution before and after the last block. The modal position moves from 0.632 to 0.920 in crop coordinates, while mass within 0.025 crop widths of the annotated right edge rises from 16.2\% to 37.0\%. The far-edge mode becomes dominant with substantial probability mass still near the annotated edge. With the image, crop and history fixed, halving the last block's attention residual for the right-edge query increases same-frame IoU from 0.527 to 0.835. This intervention identifies a contribution of the last attention update to the boundary error in this frame.

\paragraph{Propagation through box state.}
In the controlled \emph{hand-9} probe, we substitute the same slightly worse box for a single frame in both branches, reducing immediate IoU by 0.0064. Publishing it only as output leaves the next 60 predictions unchanged. Writing it to the box state reduces mean IoU by 0.721 relative to the native rollout over those frames. In a separate history perturbation on the same sequence, the mean 60-frame IoU drops from 0.7263 to 0.0059 under free rollout. Fixing the search crops to the native trajectory brings it back to 0.7263. The paired controls trace amplification to crop geometry, which changes the visual input and the projection of past boxes into crop coordinates.

\paragraph{Reading the recovery maps.}
The \emph{umbrella-19} comparison in main Fig.~5 shares the pre-intervention state and accepted output and varies box writeback. Both branches continue for 90 frames without further MLLM queries. We average attention over heads and the four coordinate queries. If $a_i$ is the resulting attention to search token $i$, $f_i$ is the fraction of its cell covered by GT and $N$ is the number of search tokens, GT enrichment is
\[
\frac{\sum_i a_i f_i / \sum_i a_i}{\sum_i f_i/N}.
\]
Unity corresponds to uniform attention over the search grid. Spatial maps use a shared scale relative to uniform attention. Boundary readout measures coordinate probability within ten image pixels of each GT edge. These two measurements distinguish where the tracker attends from how accurately it reads out the box. In this case both crops cover GT, and improved boundary readout accompanies higher enrichment in several intermediate layers and lower enrichment in the final layer.

\section{Detailed Component Comparisons}
\label{sec:supp_component_tables}
MAE uses all 188 native/raw boxes and 1,050 candidate boxes. Recall uses the 86 native and 431 candidate boxes with GT IoU $<0.4$. The false positive rate uses the 99 native and 583 candidate boxes with GT IoU $\geq0.5$. The other 3 native and 36 candidate boxes fall in the grey interval and are excluded from classification.

\paragraph{Detection and ordering.}
Table~\ref{tab:supp_input_ablation} complements the main MAE/ranking table with native-box detection. The full 64k model detects 70 of 86 bad boxes and triggers on two of 99 good boxes. Full BQP after 4k steps is the equal-update input control; the 64k row measures additional training. Rank compares the signs of the predicted and GT gains across 700 valid raw--candidate pairs, with ties receiving half credit.
\begin{table}[t]
\centering
\caption{Native-box detection in the input ablation. Recall/FPR (\%) use 86 bad/99 good boxes; the trigger is $Q<0.4$.}
\label{tab:supp_input_ablation}
\begin{tabular}{@{}lrr@{}}
\toprule
Input & Recall\% $\uparrow$ & FPR\% $\downarrow$\\
\midrule
Visual only (4k) & 54.65 & 7.07\\
Without history (4k) & 58.14 & 7.07\\
Without geometry (4k) & 69.77 & 7.07\\
Full BQP (64k) & \textbf{81.40} & \textbf{2.02}\\
\bottomrule
\end{tabular}
\end{table}
Complete inputs improve absolute estimation and ranking at equal updates in the main table. The detection results further show why quality estimation matters operationally: lower prediction error must translate into identifying bad boxes without querying too many correct ones.

\begin{table}[t]
\centering
\caption{Retrieved reference quality and diversity. Low: IoU $<0.5$ (\%); Dist.: mean CLIP cosine distance; Red.: cosine similarity $>0.95$ (\%). The comparison evaluates actual PIC retrieval against unfiltered recent raw FIFO.}
\label{tab:pic_history}\label{tab:pic_history_main}
\begin{tabular}{@{}lrrrr@{}}
\toprule
Policy & IoU $\uparrow$ & Low $\downarrow$ & Dist. $\uparrow$ & Red. $\downarrow$\\
\midrule
Raw FIFO & 0.4034 & 56.858 & 0.0579 & 58.86\\
\textbf{PIC} & \textbf{0.8990} & \textbf{0.259} & \textbf{0.0597} & \textbf{48.25} \\
\bottomrule
\end{tabular}
\end{table}
PIC's quality/identity admission filters unreliable history before representative selection. Mean IoU increases from 0.4034 to 0.8990, while low-overlap references fall from 56.858\% to 0.259\%. The modest increase in mean embedding distance accompanies lower high-similarity redundancy, consistent with maintaining complementary appearances alongside recent references.

The two FIFO comparisons isolate different aspects of the design. Unfiltered raw FIFO tests the combined value of reliable admission and retrieval. Same-admission FIFO in Table~\ref{tab:supp_hard32_controls} holds admission and reference count fixed, testing the retrieval policy within that protected setting. CLIP distance measures appearance complementarity; identity admissibility remains the responsibility of anchor verification.

\section{Response-map Certainty}
The main paper defines clipped-mass entropy on the complete $24\times24$ pre-Hann grid. All 576 cells contribute, including padding/CE regions; those masks affect ROI pooling only. Clipping at $10^{-12}$ makes an all-zero map uniform, with entropy one. Unwindowed and Hann-windowed peaks are recorded separately. Entropy measures concentration rather than identity or target overlap.

\paragraph{Native entropy operating point.}
For the missed-event comparison in Sec.~4.3 of the main paper, we set separate high-entropy alert thresholds on 84 calibration videos at a nominal 5\% false-positive budget on frames with GT IoU $\geq0.5$. We freeze those thresholds for the other 196 videos. An event is missed if no alert occurs during its consecutive low-IoU segment. Table~\ref{tab:supp_native_entropy_point} reports the realised frame-level FPR and event counts. The alert thresholds are used solely to analyse the trackers' native signals. QIRTrack's query policy is specified in Section A.3.
\begin{table}[t]
\centering
\caption{Native entropy operating point on LaSOT. FPR is measured on the 196 evaluation videos. Missed counts sustained errors without an alert.}
\label{tab:supp_native_entropy_point}
\begin{tabular}{@{}lrrr@{}}
\toprule
Tracker & Threshold & FPR (\%) & Missed/total\\
\midrule
ARTrackV2 & 0.463887 & 2.74 & 515/1,275\\
OSTrack & 0.870042 & 2.95 & 1,763/2,628\\
SUTrack & 0.775837 & 2.70 & 393/1,089\\
\bottomrule
\end{tabular}
\end{table}

\section{Additional Statistics and Cases}
\label{sec:supp_verified_statistics}
This section supplies the event-duration table cited in the main paper, model size, evaluation scopes and the full BQP confusion matrix.
\subsection{Event duration and capture}
Table~\ref{tab:supp_event_duration} describes the fixed GT-IoU/entropy $0.5/0.5$ events. Durations exclude preceding history but include permitted short peaks. Low-IoU event-core frames capture 32.56/39.98/38.08\% of all low-IoU errors on GOT-10k/LaSOT/TrackingNet, respectively, with aggregate capture 38.31\%. Parent context extends up to 30 frames before its onset; nested child events may inherit the earlier parent context start. Selection onset is not necessarily the first true identity error.
\begin{table}[t]
\centering
\caption{Event duration distribution. All durations are frames; P95 is the 95th percentile.}
\label{tab:supp_event_duration}
\begin{tabular}{@{}lrrrrr@{}}
\toprule
Domain & Events & Mean & Median & P95 & Max\\
\midrule
GOT-10k & 2,041 & 14.33 & 6 & 54 & 782 \\
LaSOT & 7,127 & 37.73 & 9 & 155.7 & 3,452 \\
TrackingNet & 55,956 & 18.18 & 8 & 64 & 539 \\
All & 65,124 & 20.20 & 8 & 72 & 3,452 \\
\bottomrule
\end{tabular}
\end{table}
\subsection{Model size}
The BQP for ARTrackV2 Base-256-seq contains 1,961,786 parameters (7,847,144 parameter bytes). The BQP for OSTrack-384 and SUTrack-L384 contains 1,775,008 per tracker (7,100,032 bytes). Each BQP has 432,394 trainable parameters.
\subsection{Evaluation scopes}
Benchmark accuracy covers the three full benchmark test sets specified in the main paper. Full-set recovery and pooled BQP detection cover LaSOT's 280 test sequences. Table~\ref{tab:supp_evaluation_scope} specifies the matched comparison unit for each subset experiment.
\begin{table}[t]
\centering
\caption{Scope of the LaSOT mechanism comparisons. $n$ counts sequences. Each row specifies the unit held fixed within that comparison.}
\label{tab:supp_evaluation_scope}
\begin{tabular}{@{}p{.30\columnwidth}rp{.51\columnwidth}@{}}
\toprule
Comparison & $n$ & Matched unit or setting\\
\midrule
Risk AUROC (G.5) & 32 & Same pre-intervention raw boxes\\
Scheduling (H) & 32 & Same CD index and root-query budget\\
Routing (D.3) & 32 & Same difficult sequences and soft cap\\
Audit removal (D.5) & 28 & Separate audit-removal cohort\\
Budget curve (I.2) & 12 & Same sequences across budget settings\\
Audit frequency (I.3) & 3 & Same 900-frame prefixes\\
\bottomrule
\end{tabular}
\end{table}

\paragraph{Fitting, calibration and measurement.}
We fit each tracker--benchmark pair's native-quality encoder and BQP on the corresponding official training split (Section A.2). Section F's 84/196-video split applies to the offline analysis of frozen native entropy. GT supplies training targets and offline evaluation labels. After the initial target annotation, online decisions use current and past images and model outputs. Benchmark accuracy spans three datasets, fixed-event recovery spans three trackers on LaSOT, and the internal-layer examples examine ARTrackV2.

\subsection{Additional qualitative cases}
\label{sec:supp_qualitative}
\begin{figure}[t]
\centering
\begin{minipage}[t]{.48\textwidth}
  \centering
  \includegraphics[width=\linewidth]{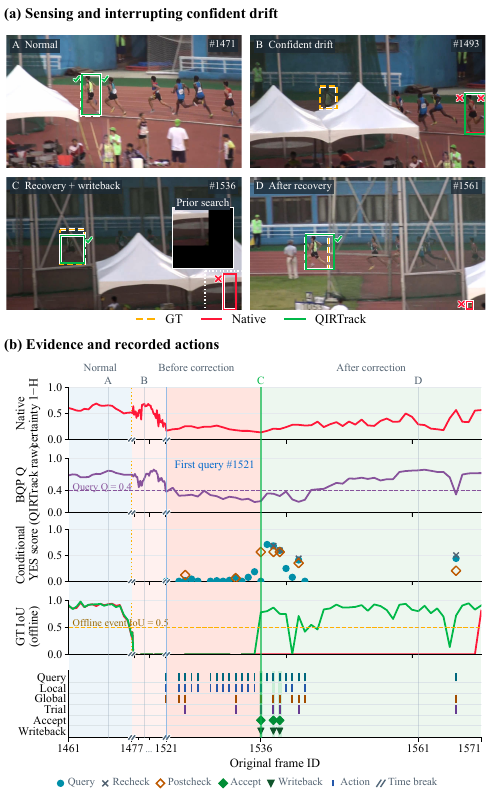}
  \caption{Global recovery after occlusion on \emph{person-7}. At frame 1536, QIRTrack recovers the original target beyond the prior search region. The compressed interval 1477--1521 retains every observation.}
  \label{fig:supp_person7}
\end{minipage}\hfill
\begin{minipage}[t]{.48\textwidth}
  \centering
  \includegraphics[width=\linewidth]{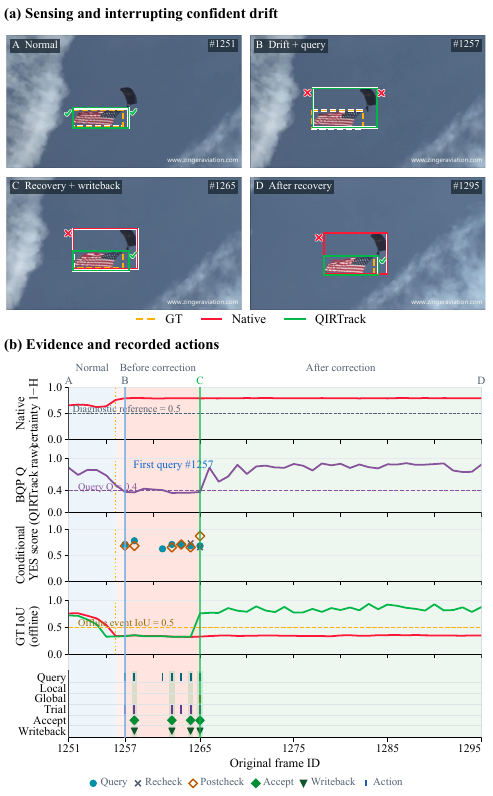}
  \caption{Early verification on \emph{flag-2}. BQP triggers a query at frame 1257. After recovery at frame 1265, QIRTrack follows the target through frame 1295.}
  \label{fig:supp_flag2}
\end{minipage}
\end{figure}

Figures~\ref{fig:supp_person7} and~\ref{fig:supp_flag2} illustrate two roles of QIRTrack on LaSOT. Global recovery in \emph{person-7} restores a target outside the prior search region. In \emph{flag-2}, BQP triggers verification while native certainty remains high. As in main Figure 3, BQP scores QIRTrack's raw boxes before the current frame's intervention. Earlier writebacks can therefore make the raw box differ from the independent native prediction. The $1-H=0.5$ line marks the native-certainty reference, and online quality queries use $\tau_Q=0.4$.

\subsection{BQP detection metrics}

\paragraph{Completed BQP evaluation.}
At $Q<0.4$, we pool frame counts across all 280 LaSOT test sequences for raw boxes on QIRTrack trajectories before current-frame recovery. Among 674,791 valid frames, 128,779 have GT IoU $<0.4$ (bad), 530,040 have IoU $\geq0.5$ (good), and 15,972 intermediate frames are outside the classification set. The confusion matrix contains TP/FN = 91,635/37,144 and FP/TN = 19,690/510,350. These counts yield 71.1568\% recall, 3.7148\% FPR, 82.3130\% precision and 76.3294\% F1 at the deployed operating point.

\paragraph{Same-frame risk comparison.}
The 32-sequence AUROC comparison scores the same raw boxes on QIRTrack trajectories before intervention. BQP reaches 0.917, compared with 0.717 for coordinate entropy and 0.734 for ARTrackV2's learned confidence head applied to the tracker's score feature. Holding frames and boxes fixed tests how much each signal reveals about localisation risk.

These results measure error ranking across thresholds and pre-recovery detection at the deployed threshold. The input ablation in Section E holds the evaluation sample fixed to compare predictor inputs. Section H then measures how evidence acquisition translates into query coverage and timing.
\section{Extended Scheduling Controls}
Table~\ref{tab:supp_random_periodic} compares CD event coverage and first-query timing using ARTrackV2-Base256-seq on 32 complete LaSOT test sequences, with a common event set and root-query budget. Coverage is the fraction of CD events queried, reported as percentage-point differences relative to Full. Delay is measured from onset among queried events. The common root budget controls opportunities for initial queries. Follow-up requests and recovery actions answer separate questions. The audit-removal control appears in Section D.5, verification-stage accounting in Section D.3, and audit scheduling in Section I.3.
\begin{table}[t]
\centering
\caption{CD query coverage and timing. Coverage differences are relative to Full. Delay: first-query median among queried events, in frames.}
\label{tab:supp_random_periodic}
\begin{tabular}{@{}lrr@{}}
\toprule
Trigger & $\Delta$Coverage (pp) $\uparrow$ & Delay $\downarrow$\\
\midrule
\textbf{Full} & \textbf{0.00} & \textbf{2} \\
Native entropy & $-15.03$ & 4.5\\
Periodic & $-7.84$ & 48\\
Random & $-9.67$ & 29\\
\bottomrule
\end{tabular}
\end{table}

\section{Semantic Request Costs}
\label{sec:supp_online_snapshot}
The main FPS values for QIRTrack are total processed LaSOT frames divided by total online wall time on a single A800, including MLLM waiting and excluding initialisation. Baseline FPS values use their published timing protocols. The mean latency of an anchor-audit request to the 4B model is 181 ms.

\paragraph{Runtime components.}
The runtime breakdown uses ARTrackV2-B256 on LaSOT. Tracking includes native prediction and feature capture, BQP covers its core quality forward pass including candidate scoring, and QIC covers evidence classification and routing. PIC covers history maintenance and retrieval, with CLIP encoding listed separately. Independent trials record their tracker execution. MLLM waiting measures elapsed request-response time, and Other covers the remaining operations. The percentages partition online wall time.

\subsection{Complete-run accounting}
In the uncapped 280-sequence LaSOT run, each verification, audit, temporal check, local selection, global localisation and postcheck counts as one logical call, including cache hits. Actual requests account for 72.31\% of logical calls and cache hits for 27.69\%. A cached response avoids a new model request. The uncapped run and the 32-sequence routing control therefore have different call budgets, and equal logical savings across stages can yield different waiting-time savings.

Throughput counts every processed tracking frame. Overlap metrics use valid GT frames. Call budgets track controller activity, and the waiting-time share captures its wall-clock cost after cache reuse and stage-specific latencies.

\subsection{Budget interventions}
The horizontal axis in main Figure 6 normalises realised logical calls by the full-budget arm on the same sequences. Tracking continues after the intervention budget is exhausted. CD Drop uses fixed native event cores as in Section D.2, while mean IoU gain pools paired frame differences over valid non-initialisation frames. The plot's subset and the uncapped full-benchmark run in Section I.1 answer different cost questions.

For frames after the half-budget cutoff, let $I^F_{\rm out}$ and $I^F_{\rm raw}$ be full-budget output and pre-intervention IoUs, and $I^H_{\rm out}$ the half-budget output IoU. Then the full-minus-half difference decomposes as
\[
I^F_{\rm out}-I^H_{\rm out} =
\underbrace{I^F_{\rm out}-I^F_{\rm raw}}_{\text{Direct}}+
\underbrace{I^F_{\rm raw}-I^H_{\rm out}}_{\text{Rollout}}.
\]
Summing each term over the post-cutoff frames and dividing by the number of valid frames in the entire evaluation gives contributions to the trajectory-level gain. Rollout pools differences carried by the evolving tracker and references. The paired feedback test and reference controls in Sections D.5 and E probe these mechanisms separately.

\subsection{Audit frequency}
Table~\ref{tab:supp_budget_cases} compares three audit intervals on the first 900 tracking frames of three LaSOT sequences using the same 4B model. The 90-frame interval gives the largest IoU gain and highest AUC with the fewest calls among the tested settings. Audit cadence governs opportunities to check high-$Q$ boxes. PIC admission uses a separate minimum gap between positive confirmations (Section A.3). Section D.5 compares scheduled audits with removing them entirely.
\begin{table}[t]
\centering
\caption{Audit-frequency control on three sequence prefixes. Interval is in frames. Gain is mean IoU improvement in percentage points. Calls include cache hits.}
\label{tab:supp_budget_cases}
\begin{tabular}{@{}rrrr@{}}
\toprule
Interval & Calls $\downarrow$ & Gain $\uparrow$ & AUC (\%) $\uparrow$\\
\midrule
90 & \textbf{1,454} & \textbf{0.7876} & \textbf{67.51}\\
45 & 1,477 & 0.5840 & 67.31\\
30 & 1,505 & 0.5840 & 67.31\\
\bottomrule
\end{tabular}
\end{table}

\end{document}